\documentclass[11pt]{article}
\usepackage[preprint]{acl}
\usepackage{times}
\usepackage{latexsym}
\usepackage[T1]{fontenc}
\usepackage[utf8]{inputenc}
\usepackage{microtype}
\usepackage{inconsolata}
\usepackage{amsmath}
\usepackage{booktabs}
\usepackage{tabularx}
\usepackage{graphicx}
\usepackage{xspace}
\usepackage{tikz}
\usetikzlibrary{arrows.meta,positioning,fit,backgrounds,calc,shapes.geometric}
\definecolor{ink}{HTML}{232323}
\definecolor{gdark}{HTML}{5C5C5C}
\definecolor{gmid}{HTML}{9A9A9A}
\definecolor{glight}{HTML}{D6D6D6}
\definecolor{gfill}{HTML}{F3F3F1}
\definecolor{accent}{HTML}{000000}
\definecolor{accentfill}{HTML}{E6E6E6}
\tikzset{
  every picture/.style={font=\small, line cap=round, line join=round},
  every node/.append style={execute at begin node={\hyphenpenalty=10000\exhyphenpenalty=10000}},
  >={Stealth[length=2.2mm,width=1.6mm]},
  vtx/.style={circle, fill=gdark, inner sep=0pt, minimum size=4.2pt},
  vtxa/.style={circle, fill=accent, inner sep=0pt, minimum size=5.2pt},
  vtxo/.style={circle, draw=gmid, fill=white, inner sep=0pt, minimum size=4.2pt},
  wedge/.style={draw=gmid, line width=0.5pt},
  wedgeo/.style={draw=gmid, line width=0.5pt, dash pattern=on 2pt off 1.5pt},
  xedge/.style={draw=gdark, line width=0.45pt},
  xedgeo/.style={draw=gdark, line width=0.45pt, dash pattern=on 2pt off 1.5pt},
  qedge/.style={draw=accent, line width=1.1pt},
  box/.style={draw=gdark, fill=white, rounded corners=1.5pt, line width=0.5pt, inner sep=4pt, align=flush center},
  boxg/.style={draw=glight, fill=gfill, rounded corners=1.5pt, line width=0.5pt, inner sep=4pt, align=flush center},
  boxa/.style={draw=accent, fill=accentfill, rounded corners=1.5pt, line width=0.7pt, inner sep=4pt, align=flush center},
  boxo/.style={draw=gmid, fill=white, rounded corners=1.5pt, line width=0.5pt, dash pattern=on 2pt off 1.5pt, inner sep=4pt, align=flush center},
  lab/.style={font=\footnotesize, text=gdark, execute at begin node={\hyphenpenalty=10000\exhyphenpenalty=10000}},
  labs/.style={font=\scriptsize, text=gdark},
}

\newcommand{\covEwasPct}{78}

\newcommand{\covClockPct}{56}

\newcommand{\covMeshPct}{5}
\newcommand{\covPapers}{5{,}851}
\newcommand{\covFullText}{3{,}946}

\newcommand{\covFetched}{2026-10-10}

\newcommand{\rtsqlTok}{19,127}

\newcommand{\rtgraphTok}{11,654}

\newcommand{\rtgraphHops}{5}
\newcommand{\rtvecTok}{100,301}

\newcommand{\rtvecCalls}{7}
\newcommand{\rtjsonTok}{562,360}
\newcommand{\rtmdTok}{1,119,426}

\newcommand{\mcQwenGraph}{95.5}

\newcommand{\mcQwenSQL}{54.5}

\newcommand{\mcQwenContextFull}{21}

\newcommand{\mcQwenSQLHopSeven}{21.2}

\newcommand{\modelname}{MethylGraph\xspace}
\title{How the storage format of methylation knowledge affects the accuracy and efficiency of AI agents}
\author{Daanish Aleem Qureshi$^{1}$, Syed Asad Rizvi$^{2}$, Jenel Armstrong$^{1}$, Aakash Patel$^{2}$, \\ \bfseries Shiyang Zhang$^{2}$, Sizhuang He$^{2}$, Peiwen Li$^{2}$, Albert Higgins-Chen$^{3}$ and David van Dijk$^{2,4}$\\[4pt]{\small $^{1}$Computational Biology and Biomedical Informatics, Yale University}\\{\small $^{2}$Department of Computer Science, Yale University}\\{\small $^{3}$Department of Psychiatry, Yale School of Medicine}\\{\small $^{4}$Department of Internal Medicine, Yale University}\\[2pt]{\small Corresponding author: Daanish Aleem Qureshi, \texttt{daanish.qureshi@yale.edu}}}

\begin{document}
\maketitle

\begin{abstract}
AI agents answer biological questions by querying databases and knowledge graphs, yet how the storage format of that knowledge affects their accuracy and efficiency has not been measured. In this work, we conduct a controlled study of different data storage formats for DNA methylation data, a domain which requires structured retrieval. We introduce \modelname, a multilayer heterogeneous knowledge graph with over 131,000 entities and 766,000 edges covering DNA methylation concepts and literature. Holding the facts fixed, we give the same agent \modelname or one of four other storage formats and compare accuracy and token use on MethylForms, a benchmark of 701 questions derived from existing DNA methylation databases. On ordinary questions, MethylGraph with gpt-5.6-luna as the model was as accurate as SQL (97.7\% against 98.3\%, 95\% CI for the difference $-1.7$ to 0.5) and used 32\% fewer tokens. On long-path questions spanning many relation types, MethylGraph was more accurate than SQL by 52.3\% (100\% against 47.7\%, 95\% CI 42.4 to 62.1) and used 83\% fewer tokens, showing that graph traversal outperforms SQL on these questions. The open-weight Qwen3.8-27B was also more accurate with \modelname on these questions. We will release MethylForms and supporting code.

\end{abstract}

\section{Introduction}\label{sec:intro}

An AI agent is a large language model (LLM) that interleaves reasoning with tool calls \citep{yao2022react,schick2023toolformer}, together with a harness, the software around the model that runs each call and decides how much of each result the model sees \citep{yang2024sweagent,barbaste2026harness}. A harness manages the tools the model can call, the context it reads, the memory it keeps, the permissions on its actions and the checks on its results \citep{zhong2026harness}. Harness engineering, the design of these components, can change what an agent achieves without changing its model: with the model held fixed, ten rounds of harness edits raised the pass rate on a coding benchmark from 69.7\% to 77.0\% \citep{lin2026ahe}. In biology, agents are used to collect single-cell data \citep{youngblut2025scbasecount}, design proteins \citep{shanehsazzadeh2026binder}, propose hypotheses \citep{gottweis2026coscientist} and query biological databases \citep{biomni2025}, often through structured query language (SQL) \citep{koretsky2026biomedsql,armstrong2026cpgatlas}.

\begin{figure}[t]
\centering
\begin{tikzpicture}[x=1cm, y=1cm, font=\fontsize{7.5}{9}\selectfont,
  fl/.style={rounded corners=2pt, line width=0.6pt, inner sep=2.5pt, align=center, text width=2.15cm},
  fls/.style={fl, draw=gdark, fill=white},
  fla/.style={fl, draw=accent, fill=accentfill, line width=0.8pt},
  flw/.style={fl, draw=gmid, fill=gfill},
  ar/.style={-{Stealth[length=2.2mm,width=2.0mm]}, line width=0.9pt, draw=gdark},
  ara/.style={ar, draw=accent}]
\def\nm{\fontsize{8.5}{10}\selectfont\bfseries}
\def\bs{1.95}
\node[boxg, text width=7.3cm, align=center, inner sep=3.5pt] (q) at (3.8,0) {\textbf{Question:} from the trait \emph{sex}, follow its EWAS associations to their CpG sites, gene regions, genes and pathways. How many distinct pathways does this chain reach from sex? (Answer: 56)};
\node[fls, minimum height=0.75cm] (ha) at (1.25,-1.3) {\nm SQL tables};
\node[flw, minimum height=0.75cm] (hb) at (3.8,-1.3) {\nm Vector index};
\node[fla, minimum height=0.75cm] (hc) at (6.35,-1.3) {\nm\textcolor{accent}{MethylGraph}};
\node[fls, minimum height=1.3cm] (da) at (1.25,-2.66) {};
\node[flw, minimum height=1.3cm] (db) at (3.8,-2.66) {};
\node[fla, minimum height=1.3cm] (dc) at (6.35,-2.66) {};
\node[anchor=north] at (1.25,-2.06) {\nm 1 SQL query};
\node[anchor=north] at (3.8,-2.06) {\nm \rtvecCalls{} searches};
\node[anchor=north] at (6.35,-2.06) {\nm 1 Cypher walk};
\foreach \i in {0,...,8} {\draw[gdark, line width=0.45pt, fill=white] (0.32+\i*0.22,-2.79) rectangle ++(0.14,0.15);}
\foreach \i in {0,...,7} {\draw[gdark, line width=0.45pt] (0.46+\i*0.22,-2.715) -- ++(0.08,0);}
\node[anchor=north] at (1.25,-2.85) {joins 9 tables};
\foreach \i in {0,...,6} {\draw[gdark, line width=0.45pt, fill=white] (2.86+\i*0.28,-2.86) -- ++(0.17,0) -- ++(0.05,0.05) -- ++(0,0.22) -- ++(-0.22,0) -- cycle;
  \foreach \l in {0.07,0.13,0.19} {\draw[gmid, line width=0.3pt] (2.89+\i*0.28,-2.86+\l) -- ++(0.15,0);}}
\node[anchor=north] at (3.8,-2.85) {over text chunks};
\foreach \i/\y in {0/-2.66,1/-2.76,2/-2.66,3/-2.76,4/-2.66,5/-2.76} {\node[vtxa] (w\i) at (5.6+\i*0.3,\y) {};}
\foreach \i [evaluate=\i as \j using int(\i+1)] in {0,...,4} {\draw[qedge] (w\i) -- (w\j);}
\node[anchor=north] at (6.35,-2.85) {\rtgraphHops{} hops to pathways};
\node[fls, minimum height=1.2cm] (ra) at (1.25,-4.26) {};
\node[flw, minimum height=1.2cm] (rb) at (3.8,-4.26) {};
\node[fla, minimum height=1.2cm] (rc) at (6.35,-4.26) {};
\foreach \x/\v/\t/\c/\k in {1.25/Right/\rtsqlTok/ink/19.127, 3.8/Wrong/\rtvecTok/gdark/100.301, 6.35/Right/\rtgraphTok/accent/11.654} {
  \node[anchor=north, align=center] at (\x,-3.72) {{\nm \v}\\\t{} tokens};
  \draw[glight, line width=0.4pt] (\x-0.975,-4.66) -- ++(\bs,0);
  \fill[\c] (\x-0.975,-4.66) rectangle ++(\k/100*\bs,0.17);}
\draw[ar] (q.south) ++(-2.55,0) -- (ha.north);
\draw[ar] (q.south) -- (hb.north);
\draw[ara] (q.south) ++(2.55,0) -- (hc.north);
\draw[ar] (ha) -- (da); \draw[ar] (da) -- (ra);
\draw[ar] (hb) -- (db); \draw[ar] (db) -- (rb);
\draw[ara] (hc) -- (dc); \draw[ara] (dc) -- (rc);
\end{tikzpicture}
\caption{For three stores that hold the same facts, one test question needs an SQL query joining nine tables, a five-hop graph walk (a hop follows one edge) or repeated vector-index searches. Token counts are per episode (one attempt at one question) and average three samples for SQL and \modelname, while the vector index count is one sample. With similarity search over text the agent missed after \rtvecCalls{} searches, and with JSON and Markdown files it missed after \rtjsonTok{} and \rtmdTok{} tokens.}
\label{fig:routes}
\end{figure}
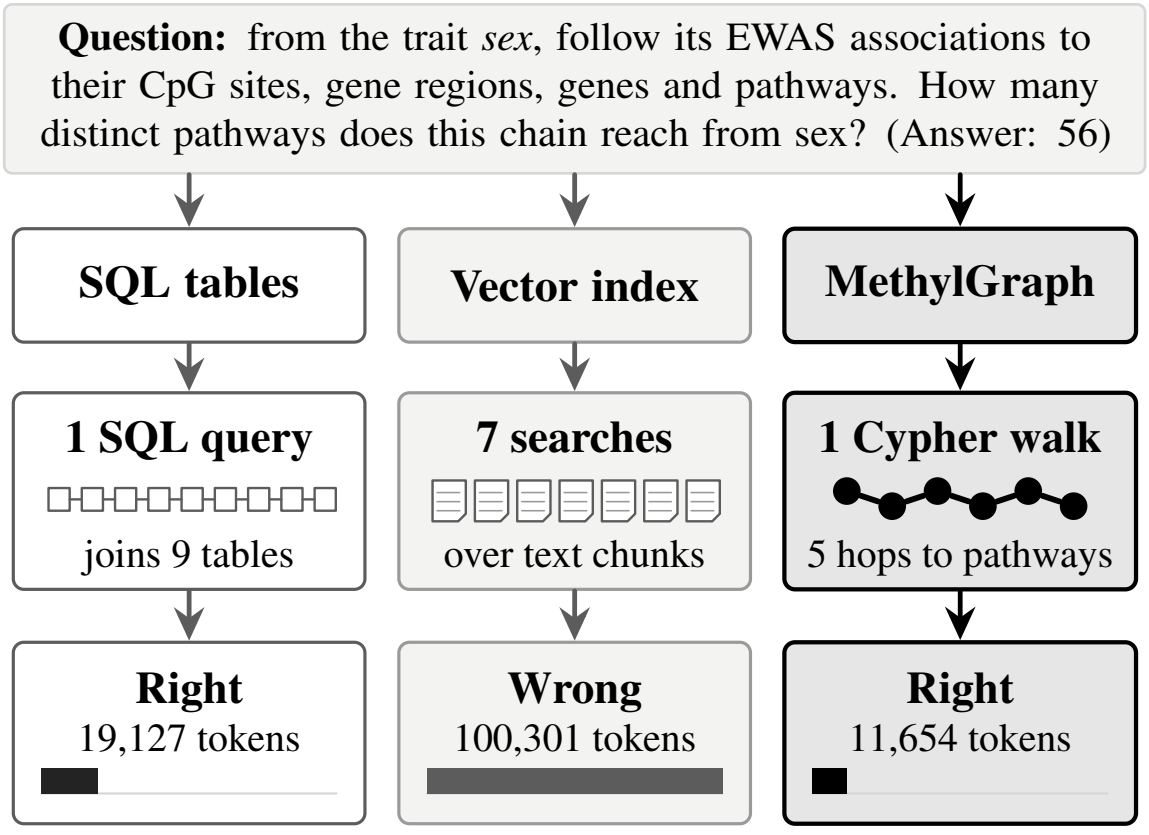

When navigating SQL tables, an agent writes queries that join tables on shared keys, so a question that links several kinds of entities requires multiple complex joins \citep{yu2018spider,li2023bird}. Graph databases instead store facts as typed edges between entities \citep{hogan2021kg} and are queried in languages such as Cypher, the query language of the Neo4j database. Graph retrieval methods traverse such graphs to choose what enters the model's input, and can use fewer tokens than retrieval over the source text \citep{edge2024graphrag,gutierrez2024hipporag}. Hetionet and PrimeKG are examples of biomedical knowledge graphs that cover genes, diseases and drugs \citep{himmelstein2017hetionet,chandak2023primekg}, and KG-RAG passes facts from such a graph to a language model \citep{soman2024kgrag}. These methods vary retrieval over a given store, and none of them holds an agent and its facts fixed while varying the store's form.

DNA methylation is a biological data modality naturally suited to a graph structure. Methylation, a chemical mark on a DNA base, regulates gene activity \citep{moore2013methylation}, and genes act together in pathways \citep{milacic2024reactome}, so methylation connects levels that run from the CpG site, a position where a cytosine is followed by a guanine, up to the phenotype. Epigenome-wide association studies (EWAS) follow that hierarchy by correlating CpG sites with traits. Epigenetic clocks \citep{horvath2013,hannum2013} are a separate literature, which uses methylation at a set of CpG sites to predict age or a health measure. Both typically use methylation arrays, which measure the share of the DNA copies of a sample that carry the mark at each CpG site \citep{armstrong2026cpgatlas}. Existing knowledge stores contain this information: EWAS Atlas curates associations from published studies \citep{ewasatlas2019}, and CpG Atlas keeps annotations of CpG sites and clocks in SQL tables behind an AI interface \citep{armstrong2026cpgatlas}.

We use DNA methylation as a case study of how data storage architecture affects AI agents. We first build \modelname, a multilayer heterogeneous knowledge graph of methylation literature and concepts from public sources, which contains 131,061 entities in six levels joined by 35 relation types and covers \covEwasPct\% of the papers behind two EWAS catalogs and \covClockPct\% of epigenetic clock papers (Section~\ref{sec:graph}). We then build MethylForms v1, a benchmark of 701 questions (Section~\ref{sec:methylforms}).
To measure how the storage format affects the agent, we give the same agent the same facts in one of five forms: \modelname, SQL tables, JSON files, Markdown files or a vector index.
On ordinary questions, such as lookups and multi-step joins, the \modelname agent matches the SQL agent's accuracy while using 32\% fewer tokens. On a 60-question subset of MethylForms, the \modelname agent is also 41.7\% more accurate than the Markdown agent, the third-best form, while using 92\% fewer tokens. On long-path questions that may use 7 or 13 relation types, the \modelname agent answers every question with 83\% fewer tokens than the SQL agent, and its accuracy lead over the SQL agent is 52.3\% (100\% against 47.7\%).
Our results show that graph traversal outperforms SQL on questions spanning many relation types.

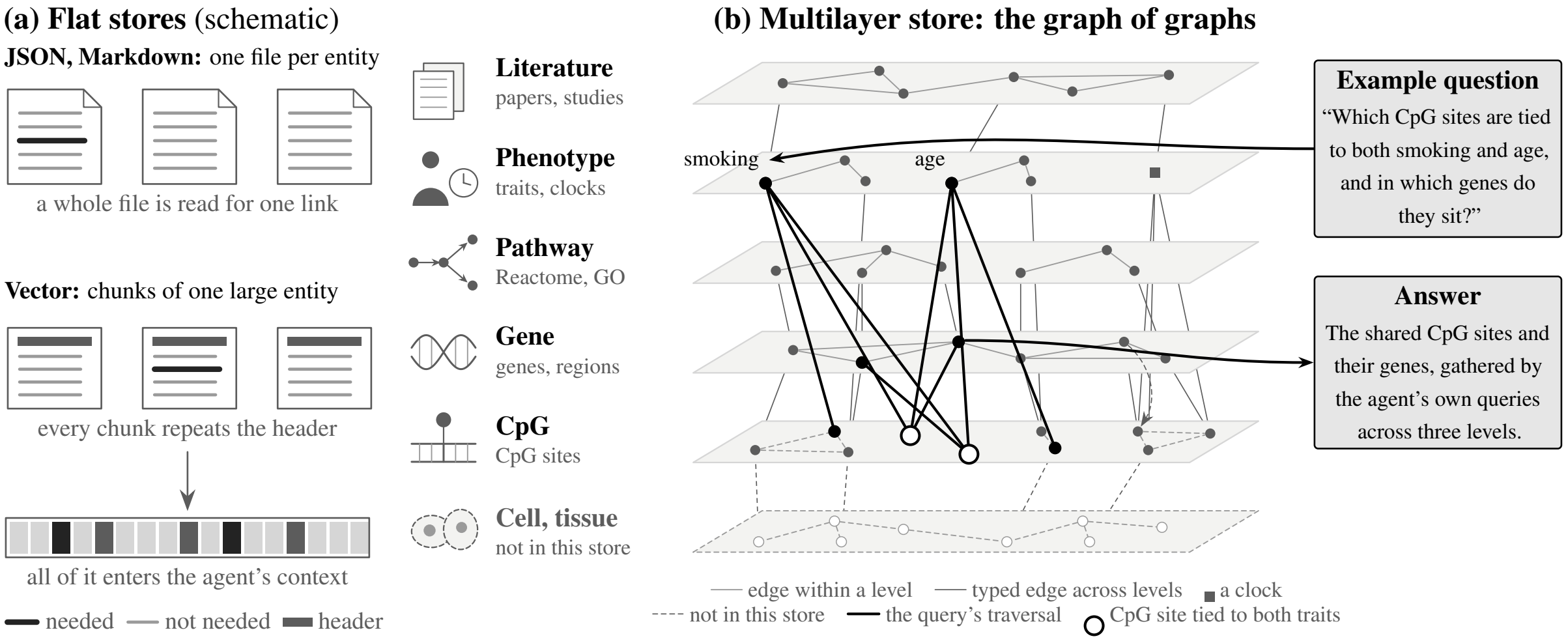
\begin{figure*}[t]
\centering
\begin{minipage}[t]{3.9cm}
{\small\textbf{(a) Flat stores} (schematic)}\par\vspace{3pt}
\begin{tikzpicture}[x=1cm,y=1cm, font=\scriptsize,
  card/.style={draw=gdark, fill=white, line width=0.5pt},
  uline/.style={draw=gmid, line width=0.9pt},
  nline/.style={draw=ink, line width=1.6pt},
  hbar/.style={fill=gdark},
  note/.style={font=\scriptsize, text=gdark, inner sep=0pt, align=center}]
\newcommand{\filecard}[3]{%
  \draw[card] (#1,#2) -- ++(0.95,0) -- ++(0,0.78) -- ++(-0.18,0.18) -- ++(-0.77,0) -- cycle;
  \draw[gdark, line width=0.4pt] (#1+0.77,#2+0.96) -- ++(0,-0.18) -- ++(0.18,0);
  \foreach \k in {1,...,5} {\ifnum\k=#3\relax\draw[nline] (#1+0.12,{#2+0.86-0.14*\k}) -- ++(0.66,0);\else\draw[uline] (#1+0.12,{#2+0.86-0.14*\k}) -- ++(0.62,0);\fi}}
\newcommand{\chunkcard}[3]{%
  \draw[card] (#1,#2) rectangle ++(0.95,0.82);
  \fill[hbar] (#1+0.1,#2+0.64) rectangle ++(0.75,0.09);
  \foreach \k in {1,...,4} {\ifnum\k=#3\relax\draw[nline] (#1+0.12,{#2+0.66-0.13*\k}) -- ++(0.66,0);\else\draw[uline] (#1+0.12,{#2+0.66-0.13*\k}) -- ++(0.62,0);\fi}}
\node[anchor=south west, inner sep=0pt, align=left] at (0,5.55) {\textbf{JSON, Markdown:} one file per entity};
\filecard{0.04}{4.4}{3}\filecard{1.41}{4.4}{0}\filecard{2.78}{4.4}{0}
\node[note, anchor=north] at (1.865,4.3) {a whole file is read for one link};
\node[anchor=south west, inner sep=0pt, align=left] at (0,3.18) {\textbf{Vector:} chunks of one large entity};
\chunkcard{0.04}{2.12}{0}\chunkcard{1.41}{2.12}{2}\chunkcard{2.78}{2.12}{0}
\node[note, anchor=north] at (1.865,2.02) {every chunk repeats the header};
\draw[gdark, line width=0.5pt, ->] (1.865,1.68) -- (1.865,1.08);
\def\sn{n}\def\sh{h}\def\segs{u,u,n,u,h,u,u,u,h,u,n,u,u,h,u,u,u}
\foreach \s [count=\i from 0] in \segs {
  \pgfmathsetmacro\xa{0.06+0.2165*\i}
  \ifx\s\sn\fill[ink] (\xa,0.65) rectangle ++(0.18,0.32);\else\ifx\s\sh\fill[gdark] (\xa,0.65) rectangle ++(0.18,0.32);\else\fill[glight] (\xa,0.65) rectangle ++(0.18,0.32);\fi\fi}
\draw[gdark, line width=0.5pt] (0.02,0.61) rectangle (3.71,1.01);
\node[note, anchor=north] at (1.865,0.51) {all of it enters the agent's context};
\node[note, anchor=north west, align=left] at (0,0.06) {%
  \tikz[baseline=-0.6ex]\draw[nline](0,0)--(0.3,0); needed\enspace
  \tikz[baseline=-0.6ex]\draw[uline](0,0)--(0.3,0); not needed\enspace
  \tikz[baseline=-0.6ex]\fill[hbar](0,-0.045) rectangle (0.3,0.045); header};
\end{tikzpicture}
\end{minipage}\hfill
\begin{minipage}[t]{\dimexpr\textwidth-3.9cm-6pt\relax}\centering
{\small\textbf{(b) Multilayer store: the graph of graphs}}\par\vspace{3pt}
\scalebox{0.70}{%
\begin{tikzpicture}[x=1cm,y=1cm, font=\normalsize,
  ic/.style={draw=gdark, line width=0.6pt},
  icf/.style={draw=gdark, fill=gfill, line width=0.6pt}]
\def\W{7.2}
\newcommand{\plane}[2]{%
  \begin{scope}[shift={(0,#1)}, cm={1,0,0.5,0.3,(0,0)}]
    \fill[gfill] (0,0) rectangle (\W,2);
    \draw[#2] (0,0) rectangle (\W,2);
  \end{scope}}
\newcommand{\pt}[3]{({#1+0.5*#2},{0.3*#2+#3})}
\newcommand{\iconlit}{%
  \draw[icf] (-0.2,-0.28) rectangle (0.2,0.2);
  \draw[icf, fill=white] (-0.3,-0.36) rectangle (0.1,0.12);
  \foreach \y in {-0.24,-0.14,-0.04,0.04} \draw[gmid, line width=0.5pt] (-0.23,\y) -- (0.03,\y);}
\newcommand{\iconphen}{%
  \fill[gdark] (-0.13,0.13) circle (0.085);
  \fill[gdark] (-0.31,-0.33) arc[start angle=180, end angle=0, radius=0.18] -- cycle;
  \draw[icf, fill=white] (0.2,-0.1) circle (0.14);
  \draw[gdark, line width=0.6pt] (0.2,-0.1) -- (0.2,-0.01) (0.2,-0.1) -- (0.27,-0.12);}
\newcommand{\iconpath}{%
  \draw[gdark, line width=0.6pt, -{Stealth[length=1.3mm,width=1.1mm]}] (-0.26,0) -- (-0.03,0);
  \draw[gdark, line width=0.6pt, -{Stealth[length=1.3mm,width=1.1mm]}] (0.03,0.02) -- (0.24,0.2);
  \draw[gdark, line width=0.6pt, -{Stealth[length=1.3mm,width=1.1mm]}] (0.03,-0.02) -- (0.24,-0.2);
  \fill[gdark] (-0.3,0) circle (0.05) (0.0,0) circle (0.05) (0.29,0.23) circle (0.05) (0.29,-0.23) circle (0.05);}
\newcommand{\icongene}{%
  \foreach \x in {-0.24,-0.12,0,0.12,0.24} \draw[gmid, line width=0.5pt] (\x,{0.17*sin(deg(\x*9))}) -- (\x,{-0.17*sin(deg(\x*9))});
  \draw[gdark, line width=0.8pt, domain=-0.32:0.32, samples=40] plot (\x,{0.17*sin(deg(\x*9))});
  \draw[gdark, line width=0.8pt, domain=-0.32:0.32, samples=40] plot (\x,{-0.17*sin(deg(\x*9))});}
\newcommand{\iconcpg}{%
  \draw[gdark, line width=0.8pt] (-0.32,-0.2) -- (0.32,-0.2) (-0.32,-0.02) -- (0.32,-0.02);
  \foreach \x in {-0.24,-0.12,0.12,0.24} \draw[gmid, line width=0.5pt] (\x,-0.2) -- (\x,-0.02);
  \draw[gdark, line width=0.8pt] (0,-0.2) -- (0,-0.02);
  \draw[gdark, line width=0.6pt] (0,-0.02) -- (0,0.16);
  \fill[gdark] (0,0.22) circle (0.075);}
\newcommand{\iconcell}{%
  \draw[icf, dash pattern=on 2pt off 1.2pt] (-0.12,0) ellipse (0.2 and 0.16);
  \draw[icf, dash pattern=on 2pt off 1.2pt] (0.17,0.02) ellipse (0.17 and 0.2);
  \fill[gmid] (-0.14,0.01) circle (0.06) (0.18,0.04) circle (0.055);}
\plane{0}{draw=gmid, line width=0.5pt, dash pattern=on 2pt off 1.5pt}
\plane{1.3}{draw=glight, line width=0.6pt}
\plane{2.6}{draw=glight, line width=0.6pt}
\plane{3.9}{draw=glight, line width=0.6pt}
\plane{5.2}{draw=glight, line width=0.6pt}
\plane{6.5}{draw=glight, line width=0.6pt}
\foreach \n/\x/\y in {c1/1.3/1.5, c2/0.7/0.5, c3/1.9/0.5, c4/2.5/1.1, c5/4.9/1.5, c6/4.3/0.5, c7/5.5/0.5, c8/6.2/1.2}
  \node[vtxo] (\n) at \pt{\x}{\y}{0} {};
\draw[wedgeo] (c1)--(c2) (c1)--(c3) (c1)--(c4) (c5)--(c6) (c5)--(c7) (c5)--(c8) (c4)--(c6);
\foreach \n/\x/\y in {g1/0.6/0.6, g2/1.3/1.5, g3/2.0/0.5, g4/2.5/1.3, g5/3.8/0.4, g6/4.3/1.5, g7/4.9/0.7, g8/5.7/1.5, g9/6.3/0.6, g10/6.8/1.4}
  \node[vtx] (\n) at \pt{\x}{\y}{1.3} {};
\draw[wedgeo] (g1)--(g2) (g1)--(g3) (g2)--(g3) (g6)--(g7) (g8)--(g9) (g9)--(g10) (g8)--(g10);
\foreach \n/\x/\y in {n1/0.9/1.1, n2/2.2/0.5, n3/3.1/1.5, n4/4.4/0.7, n5/5.5/1.5, n6/6.5/0.7}
  \node[vtx] (\n) at \pt{\x}{\y}{2.6} {};
\draw[wedge] (n1)--(n2) (n2)--(n3) (n1)--(n3) (n3)--(n4) (n4)--(n5) (n5)--(n6) (n4)--(n6);
\foreach \n/\x/\y in {w1/2.0/1.6, w2/0.9/0.6, w3/2.2/0.5, w4/3.2/0.8, w5/5.2/1.6, w6/4.5/0.5, w7/6.1/0.6}
  \node[vtx] (\n) at \pt{\x}{\y}{3.9} {};
\draw[wedge] (w1)--(w2) (w1)--(w3) (w1)--(w4) (w5)--(w6) (w5)--(w7);
\node[vtx] (k1) at \pt{1.4}{1.6}{5.2} {};
\node[vtxa] (smk) at \pt{0.8}{0.5}{5.2} {};
\node[vtx] (t2) at \pt{2.2}{0.6}{5.2} {};
\node[vtx] (k2) at \pt{4.0}{1.6}{5.2} {};
\node[vtxa] (age) at \pt{3.5}{0.5}{5.2} {};
\node[vtx] (t4) at \pt{4.6}{0.6}{5.2} {};
\node[vtx, regular polygon, regular polygon sides=4, minimum size=6pt] (clk) at \pt{6.2}{1.0}{5.2} {};
\draw[wedge] (k1)--(smk) (k1)--(t2) (k2)--(age) (k2)--(t4);
\node[font=\small, text=accent, anchor=south east, inner sep=2.5pt] (smklab) at (smk.north) {smoking};
\node[font=\small, text=accent, anchor=south east, inner sep=2.5pt] at (age.north) {age};
\foreach \n/\x/\y in {l1/0.8/1.0, l2/1.9/1.6, l3/2.8/0.5, l4/4.0/1.3, l5/5.2/0.6, l6/6.2/1.4}
  \node[vtx] (\n) at \pt{\x}{\y}{6.5} {};
\draw[wedge] (l1)--(l2) (l2)--(l3) (l1)--(l3) (l3)--(l4) (l4)--(l5) (l5)--(l6) (l4)--(l6);
\begin{scope}[on background layer]
\draw[xedgeo] (g1)--(c2) (g3)--(c3) (g7)--(c6) (g9)--(c7);
\draw[xedge] (g1)--(n1) (g3)--(n2) (g6)--(n4) (g8)--(n5) (g10)--(n6);
\draw[xedge] (n1)--(w2) (n2)--(w3) (n3)--(w4) (n4)--(w6) (n6)--(w7);
\draw[xedge] (clk)--(g8) (clk)--(g9) (clk)--(g10);
\draw[xedge] (t2)--(g3) (t4)--(g6);
\draw[xedge] (smk)--(l1) (age)--(l4) (clk)--(l6);
\end{scope}
\draw[xedgeo, ->] (n5) to[bend left=40] (g8);
\draw[qedge] (smk)--(g2) (smk)--(g4) (smk)--(g5);
\draw[qedge] (age)--(g4) (age)--(g5) (age)--(g7);
\draw[qedge] (g4)--(n3) (g5)--(n2);
\node[vtxa] at (g2) {}; \node[vtxa] at (g7) {};
\foreach \g in {g4,g5} \node[circle, draw=accent, line width=1.1pt, fill=white, inner sep=0pt, minimum size=7.5pt] at (\g) {};
\node[vtxa] at (n2) {}; \node[vtxa] at (n3) {};
\node[vtxa] at (smk) {}; \node[vtxa] at (age) {};
\foreach \z/\a/\b/\ic in {6.5/Literature/{papers, studies}/\iconlit, 5.2/Phenotype/{traits, clocks}/\iconphen, 3.9/Pathway/{Reactome, GO}/\iconpath, 2.6/Gene/{genes, regions}/\icongene, 1.3/CpG/{CpG sites}/\iconcpg} {
  \node[anchor=west, align=left] at (-3.0,\z+0.3) {\textbf{\a}\\[-2pt]{\small\color{gdark}\b}};
  \begin{scope}[shift={(-3.62,\z+0.3)}, scale=1.45] \ic \end{scope}
}
\node[anchor=west, align=left] at (-3.0,0.3) {\textbf{\color{gdark}Cell, tissue}\\[-2pt]{\small\color{gdark}not in this store}};
\begin{scope}[shift={(-3.62,0.3)}, scale=1.45] \iconcell \end{scope}
\node[boxa, text width=3.3cm, align=flush center, anchor=west] (q) at (9.0,5.85)
  {\textbf{Example question}\\[1pt]\small ``Which CpG sites are tied to both smoking and age, and in which genes do they sit?''};
\node[boxa, text width=3.3cm, align=flush center, anchor=west] (r) at (9.0,2.75)
  {\textbf{Answer}\\[1pt]\small The shared CpG sites and their genes, gathered by the agent's own queries across three levels.};
\draw[qedge, ->] (q.west) to[out=180, in=10] ($(smklab.east)+(0.05,0)$);
\draw[qedge, ->] ($(n3)+(0.1,0.02)$) to[out=0, in=180] (r.west);
\node[font=\small, text=gdark, anchor=north, align=center] at (4.4,-0.3) {%
  \tikz[baseline=-3pt]\draw[wedge](0,0)--(0.45,0); edge within a level\quad
  \tikz[baseline=-3pt]\draw[xedge](0,0)--(0.45,0); typed edge across levels\quad
  \tikz[baseline=-0.6ex]\node[vtx, regular polygon, regular polygon sides=4, minimum size=6pt]{}; a clock\\
  \tikz[baseline=-3pt]\draw[xedgeo](0,0)--(0.45,0); not in this store\quad
  \tikz[baseline=-3pt]\draw[qedge](0,0)--(0.45,0); the query's traversal\quad
  \tikz[baseline=-0.6ex]\node[circle, draw=accent, line width=1.1pt, fill=white, inner sep=0pt, minimum size=7.5pt]{}; CpG site tied to both traits};
\end{tikzpicture}%
}
\end{minipage}
\caption{Flat stores fill the agent's context with text the answer does not need, which the multilayer graph avoids. (a) JSON and Markdown keep one file per entity, so the agent may read a whole file to find one link. The vector index repeats an entity's header in every chunk. (b) In the multilayer graph, each level is a graph of its own (grey edges), and typed edges join the levels. Dashed edges mark biology the store leaves out, such as cell types and co-methylation (sites whose methylation varies together). The bold black path traces one question, from two traits to the CpG sites tied to both (open circles) and then to the genes those sites sit in.}
\label{fig:gog}
\end{figure*}

\section{Related work}
\label{sec:related}
Text-to-SQL benchmarks moved from cross-domain schemas \citep{yu2018spider} to large databases \citep{li2023bird}, with benchmarks for graph query languages following, among them CypherBench over Wikidata \citep{feng2025cypherbench}, Text2Cypher \citep{ozsoy2025text2cypher} and GQLBench over hundreds of graph databases \citep{su2026gqlbench}. \citet{sequeda2023benchmark} found that a knowledge-graph layer over an enterprise SQL database tripled GPT-4's accuracy, but its graph condition carried an ontology the SQL condition lacked. In our study, the SQL schema matches the graph's typed edges, with its own table for each relation and pair of entity types. \citet{vejvar2025spider4ssc} constructed 4,525 equivalent SQL, SPARQL and Cypher queries in Spider4SSC via the S2CLite parser. In SM3-Text-to-Query \citep{sivasubramaniam2024sm3}, four LLMs given the schema in their prompt wrote queries for the same patient records in four languages, and SQL beat Cypher in 9 of 12 settings. In these studies no agent runs its queries and reads the results, and no study includes files or vector search.

Retrieval agents read structured data over several steps: StructGPT reads it through interfaces \citep{jiang2023structgpt}, and GeAR adds graph expansion to a multi-step retrieval agent \citep{shen2025gear}. GraphRAG and HippoRAG build graphs from text for retrieval \citep{edge2024graphrag,gutierrez2024hipporag}. M$^3$GQA tests GraphRAG methods on multi-entity questions \citep{peng2025m3gqa}, and BioHopR asks multi-hop questions over a biomedical graph \citep{kim2025biohopr}. These compare retrieval methods over a given store, and some studies also found that graph retrieval can save tokens compared with working from the source text \citep{edge2024graphrag,gutierrez2024hipporag,soman2024kgrag}. Studies of tables given as text or images \citep{zhou2025textsimages} and of entity serializations \citep{yin2025serialization} compare the forms of a model's input, and neither holds an agent fixed while varying the store it queries.

\section{Methods}
\label{sec:methods}
\begin{figure*}[t]
\centering
\resizebox{0.94\textwidth}{!}{\begin{tikzpicture}[node distance=3mm,
  flow/.style={draw=gdark, line width=0.55pt, ->},
  arm/.style={box, text width=3.3cm, align=flush left, font=\footnotesize, inner sep=3pt},
  armo/.style={boxo, text width=3.3cm, align=flush left, font=\footnotesize, inner sep=3pt}]
\node[boxg, text width=2.2cm] (facts) at (0,0) {\textbf{One fact set}\\[1pt]{\scriptsize 131,061 entities\\766,902 edges\\2,300,278 triples\par}};
\node[labs, below=0.6mm of facts, align=center] {each form is read\\back to the same triples};
\node[arm, anchor=west] (B) at (3.0,1.95) {\textbf{SQL} tables (SQLite)\\[-1pt]{\scriptsize\ttfamily schema(), sql()}};
\node[arm, anchor=west, draw=accent, fill=accentfill, line width=0.7pt] (F) at (3.0,0.98) {\textbf{MethylGraph} {\scriptsize(Neo4j)}\\[-1pt]{\scriptsize\ttfamily schema(), cypher()}};
\node[armo, anchor=west] (C) at (3.0,0.0) {\textbf{JSON} files\\[-1pt]{\scriptsize\ttfamily list, read lines, grep}};
\node[armo, anchor=west] (D) at (3.0,-0.98) {\textbf{Markdown} files\\[-1pt]{\scriptsize\ttfamily list, read lines, grep}};
\node[armo, anchor=west] (V) at (3.0,-1.95) {\textbf{Vector} index\\[-1pt]{\scriptsize\ttfamily search(query, k)}};
\foreach \a in {B,F,C,D,V} \draw[->, gmid] (facts.east) -- (\a.west);
\node[labs, anchor=south] at (B.north) {five forms, each with its own tools};
\node[boxg, text width=4.55cm, align=flush left, font=\footnotesize, anchor=north west] (shared) at (7.75,2.5)
  {\textbf{The same for every arm}\\[-1pt]{\scriptsize system prompt, one sentence per relation type, answer format and limits. SQL and Cypher also get a short dialect card}};
\node[box, text width=1.2cm, font=\footnotesize] (q) at (8.45,0.35) {question};
\node[boxa, text width=1.55cm, font=\footnotesize] (m) at (10.25,0.35) {\textbf{model call}\\{\scriptsize gpt-5.6-luna}};
\node[box, text width=1.2cm, font=\footnotesize] (a) at (12.35,0.35) {\textbf{answer}};
\node[box, text width=1.55cm, font=\footnotesize] (t) at (10.25,-1.25) {\textbf{tool call}\\{\scriptsize one query on\\the arm's store\par}};
\node[box, text width=1.2cm, font=\footnotesize] (s) at (12.35,-1.25) {\textbf{scorer}\\{\scriptsize against\\ground truth\par}};
\draw[flow] (shared.south -| m.north) -- (m.north);
\draw[flow] (q) -- (m);
\draw[flow] (m) -- (a);
\draw[flow] (a) -- (s);
\draw[flow, accent, line width=0.8pt] ($(m.south)+(0.3,0)$) -- node[right, labs, text=accent] {query} ($(t.north)+(0.3,0)$);
\draw[flow, accent, line width=0.8pt] ($(t.north)+(-0.3,0)$) -- node[left, labs, text=accent] {rows} ($(m.south)+(-0.3,0)$);
\node[labs, anchor=north, align=center] at ($(t.south)+(0.6,-0.08)$) {repeats for at most 25 turns, 300\,s a tool call\\and 1,800\,s an episode. Each result is cut\\at 200 rows or 20,000 characters};
\draw[gmid, line width=0.5pt] ($(B.east)+(0.15,0)$) -- ($(V.east)+(0.15,0)$);
\foreach \a in {B,F,C,D,V} \draw[gmid, line width=0.5pt] (\a.east) -- ++(0.15,0);
\coordinate (bx) at ($(B.east)+(0.15,0)$);
\draw[flow, gmid] (bx |- t.west) -- node[above, labs] {each arm's tools} (t.west);
\end{tikzpicture}}
\caption{Design and agent flow: we write one set of facts into five forms and read each back to check that it holds the source's triples. In each turn the model calls a tool or answers, and code scores the answer against the ground truth. Dashed arms ran on a 60-question subset only. Limits are those of the main run (Section~\ref{sec:protocol}).}
\label{fig:flow}
\end{figure*}
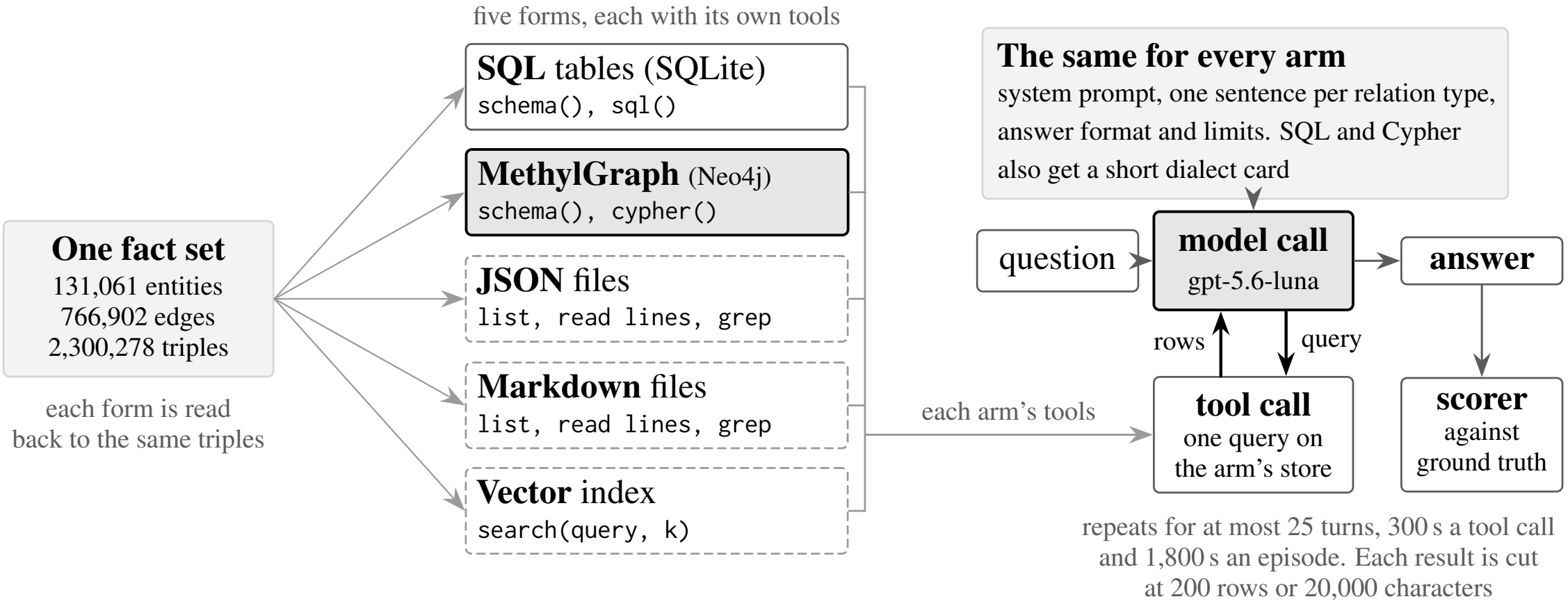

\subsection{Building MethylGraph}
\label{sec:build}
Methylation knowledge exists across several separate sources: an array manifest places CpG sites in gene regions, a clock's paper lists its CpG sites, and an EWAS catalog ties CpG sites to traits. To follow this structure, we built \modelname, a multilayer heterogeneous knowledge graph \citep{kivela2014multilayer,sun2012hin}. Each level is a layer with its own links and typed edges join the layers, and entities and relations come in many types. We took each level from the source that curates it (Fig.~\ref{fig:store}a, Appendix~\ref{app:sources}). Clocks and their CpG lists came from methylCIPHER and the CpG Atlas \citep{armstrong2026cpgatlas}, and EWAS associations from the EWAS Atlas \citep{ewasatlas2019}. We joined the levels using each source's own records, so every source-built relation type copies a link that a source states (example in Table~\ref{apptab:examples-src}). We stored each EWAS association as an entity of its own, linked to its CpG site, its trait and its study, so that the study behind every association is one hop away.

To hold facts about epigenetic clocks that are recorded in the literature, such as which exposures change them and in which tissues, we added a literature layer that links each paper to the clocks, exposures and outcomes it reports. We called gpt-5.6-luna, the model the agent also uses (Section~\ref{sec:arms}), once for each of the 5,569 papers with a PubMed identifier. Each call read the title and abstract, plus the full text where PubMed Central holds it, and returned one JSON record. The record lists the clocks the paper developed or evaluated, the paper's exposures, outcomes, tissues and methods, and its findings: a clock tested against an exposure or outcome. Appendix~\ref{app:sources} describes how names were mapped.

\subsection{Five forms}
\label{sec:forms}
To hold the facts fixed, we wrote one set of facts into five forms (Fig.~\ref{fig:flow}, Table~\ref{apptab:arms} in Appendix~\ref{app:arms}). A form is one way of laying out the same facts, and a form with the tools that reach it is an arm. We chose SQL tables because one methylation database already serves this knowledge to an AI interface in that form \citep{armstrong2026cpgatlas}, and the multilayer graph because it matches the shape of the knowledge. We also added JSON files, Markdown files and a vector index \citep{lewis2020rag} because those are common ways of storing data. The SQL form as built holds 30 entity tables and 105 edge tables, one per relation and pair of entity types. We confirmed each form holds the same triples (entity, relation, and entity or value) by reading every triple and matching it against the source.

\subsection{The agent}
\label{sec:arms}
Every arm gets the same system prompt and the same one-sentence description of each relation type (Fig.~\ref{fig:flow}, Appendix~\ref{app:prompt}). The prompt says what the store holds, tells the agent to use its tools rather than memory and fixes the answer format. The SQL and graph arms also get a dialect card each, a short guide to SQL or to Cypher, and the two cards have equal length. For paths, the Cypher card shows the built-in \texttt{shortestPath()} function and the SQL card shows a recursive query, one that repeats a join step from one entity and stops at the shortest depth that reaches the target.

In the experiment, every arm has the same limits per episode: one attempt, 25 turns or model calls, and 1,800\,s. Each tool call has 300\,s and returns at most 200 rows or 20,000 characters, except the schema, which returns whole. Pilot runs set the time limits, and the other limits are harness defaults, seldom reached (Appendices~\ref{app:pilots} and~\ref{app:arms}). The main run's model is gpt-5.6-luna at its default sampling settings, called through an API gateway. Outside the main run (Section~\ref{sec:protocol}), the SQL and graph arms ran on Claude Haiku 5.5, called by API under the same limits, and the open-weight Qwen3.8-27B on our server (Appendix~\ref{app:added}). Qwen3.8-27B ran with a 32k-token context window. Because it is slower per token on our A40 GPU, it had up to 4\,h and 100 turns per episode on the 44 many-type path questions (Section~\ref{sec:methylforms}). An episode that ends at a turn, time or context limit is scored as incorrect. An episode's token count sums its input tokens, cached or not, and output tokens from the gateway's per-call counts.

\subsection{Retrieval from the graph}
\label{sec:retrieval}
The agent retrieves knowledge by writing queries against the store and reading their results (Fig.~\ref{fig:flow}). For the graph store it first reads the schema, which lists the node types, the relation types and the node types each relation connects, and then writes Cypher queries. We write the graph as a set $E$ of typed edges, where an edge $(u, r, w)$ links node $u$ to node $w$ through a relation of type $r$.

A query anchors on the entities that the question names and expands from them through a sequence of $k$ relation types $r_1, \dots, r_k$. Starting from the set $A_0$ of named entities, the $i$-th step collects the nodes that relation type $r_i$ links to the previous set,
\begin{equation}
A_i = \{\, w \mid (u, r_i, w) \in E,\ u \in A_{i-1} \,\}.
\label{eq:expand}
\end{equation}
The database performs this expansion and returns a filtered or aggregated view of the final set $A_k$, such as a count or a list of names, so the intermediate sets never enter the agent's context. The agent reads each result before it writes the next query and answers once the results suffice. Every other arm runs the same loop of querying and reading with its own tools, so the arms differ only in the store, its tools and any dialect card.

\subsection{MethylForms v1}
\label{sec:methylforms}
\begin{figure*}[t]
\centering
\input{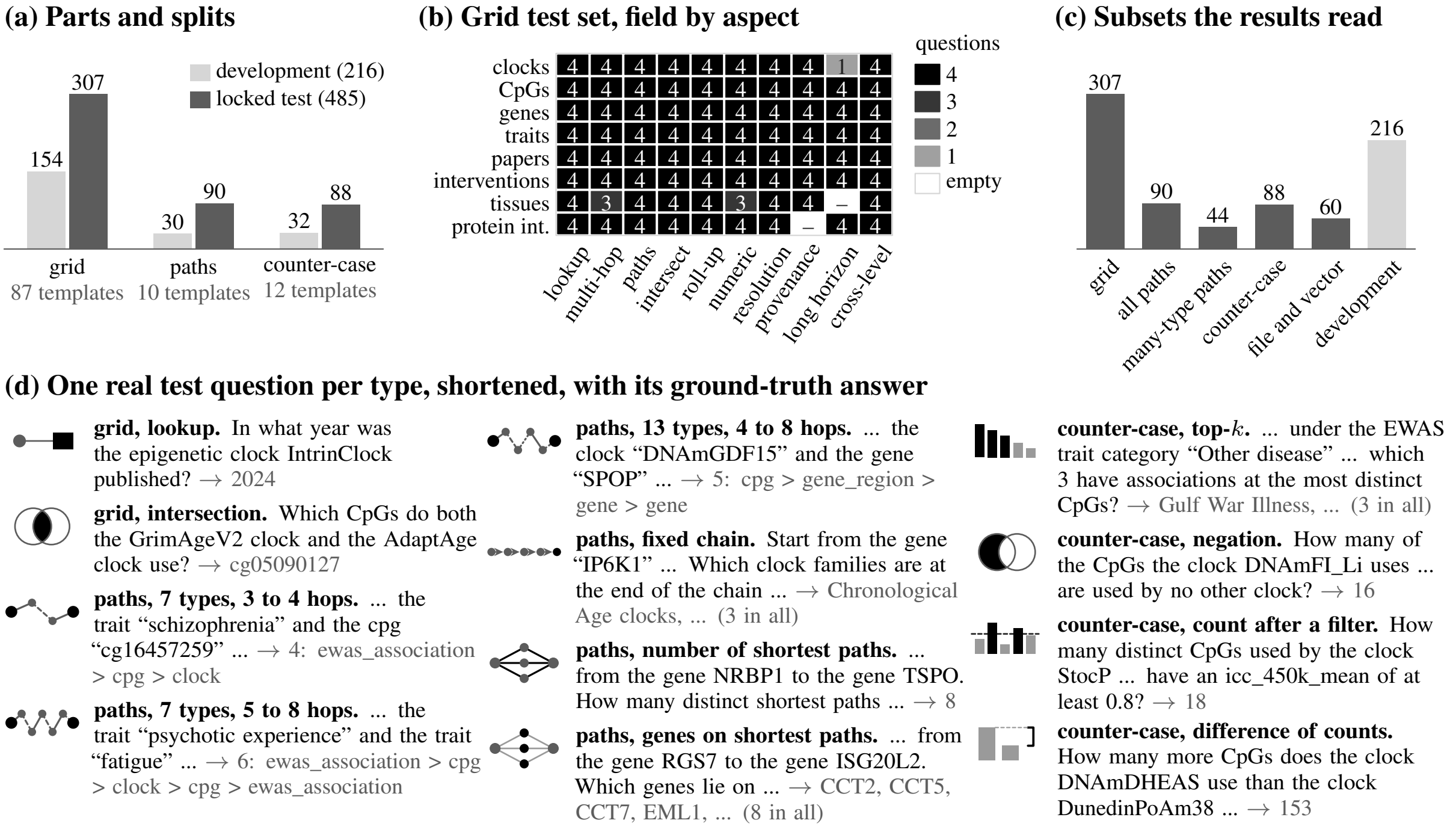}
\caption{MethylForms v1. (a) The three parts, grid, paths and counter-case, split by a fixed seed into development (light) and locked test (dark) questions, with each part's number of templates. (b) The grid's 307 test questions by field (rows) and aspect (columns), with a dash for an empty cell. (c) The results use the test subsets shown, including the many-type paths and the 40 grid and 20 path questions of the file and vector arms. (d) One real test question per type, shortened, with its ground-truth answer and a sketch of its type. In a sketch the black mark shows what the question asks for, or a path's two ends. A paths label gives the relation types a path may use and its length in hops. A path ground truth gives its length and then the entity types between its two ends, and ``($n$ in all)'' marks a shortened list. Appendix~\ref{app:prompt} gives one question in full.}
\label{fig:overview}
\end{figure*}

To compare the forms we built MethylForms, a set of 701 questions generated from 109 templates, fixed question patterns with slots for entities, so that one template yields several questions (Fig.~\ref{fig:overview}). The questions fall into three parts. The first, the grid, holds ordinary questions, on which we expected the forms to tie. Each grid question pairs a field, one kind of entity such as clocks, genes or papers, with an aspect, an operation such as a lookup, a multi-step join or a roll-up of a hierarchy. The second part asks about paths, on which we expected a graph to win. A shortest-path question names two entities and a set of relation types and expects the shortest route between the two. The 7-type set joins the biological levels and includes gene-to-gene interactions, and the 13-type set adds six types from the literature and vocabulary layers, such as citation between papers. We call two shapes the ``many-type'' paths: 7-type paths of 5 to 8 hops and all 13-type paths, of 4 to 8 hops. The third part, the counter-case, asks for the top $k$ (the $k$ highest-ranked items after grouping), for negation, for counts after a filter and for differences or ratios of counts, which we expected SQL to express more directly than Cypher. A fixed seed split each part into development questions (216) and locked test questions (485), on which we report every result.

We computed every ground-truth answer in Python over the fact files, and each question has exactly one right answer: a path has one length and one sequence of entity types, a ranking has no tie at rank $k$, and a set has distinct members. We kept a question only if an SQL query and a Cypher query, written separately, both returned the Python answer. In a path answer, a step through a clock shows only that the entities on either side of it share CpG sites of that clock. To check that questions read as intended, a domain expert among the authors checked 50 of their ground truths, drawn with a fixed seed across the three parts, and marked 46 right, 1 unclear and 3 wrong. The 3 marked wrong are right only for the store as built, which omits the CpG lists of principal-component clocks and any gene that is not at or nearest a clock CpG site. We kept these 3 and scored them against the store as built.

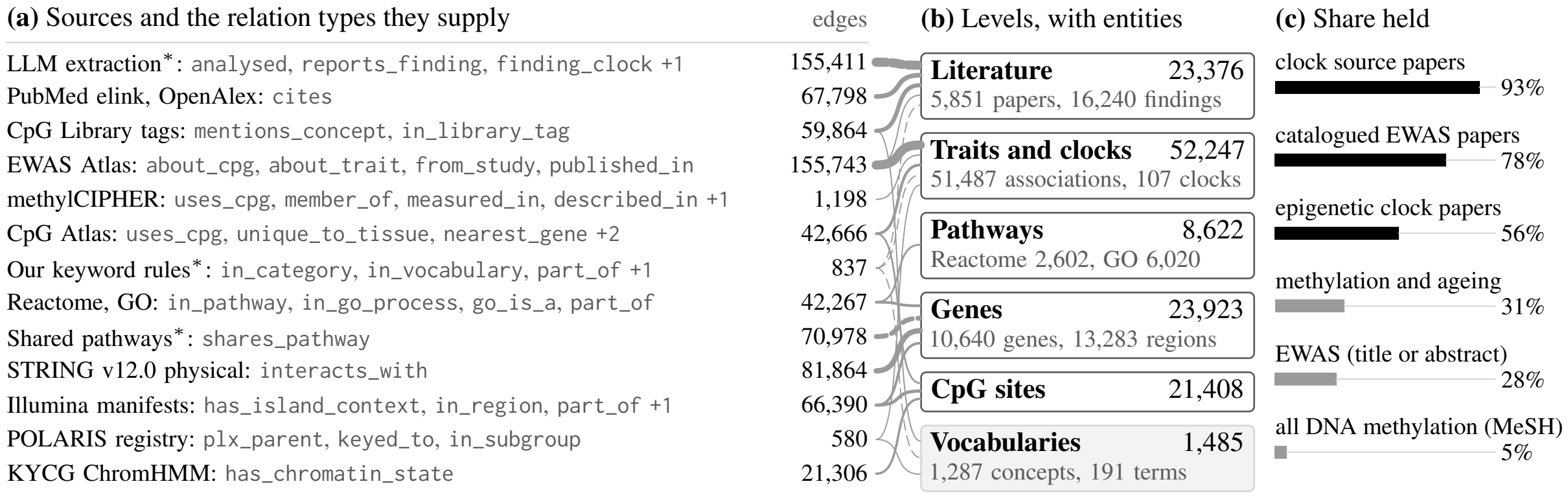
\begin{figure*}[t]
\centering
\begin{tikzpicture}[x=1cm, y=1cm, font=\fontsize{7}{8.2}\selectfont]
\node[anchor=south west, inner sep=0pt, font=\fontsize{8}{9.4}\selectfont] at (0.00,0.12) {\textbf{(a)} Sources and the relation types they supply};
\node[anchor=south east, inner sep=0pt, text=gdark] at (8.80,0.12) {edges};
\node[anchor=south west, inner sep=0pt, font=\fontsize{8}{9.4}\selectfont] at (9.33,0.12) {\textbf{(b)} Levels, with entities};
\node[anchor=south west, inner sep=0pt, font=\fontsize{8}{9.4}\selectfont] at (12.95,0.12) {\textbf{(c)} Share held};
\draw[glight, line width=0.4pt] (0.00,0.02) -- (8.80,0.02);
\node[anchor=north west, inner sep=0pt, text width=8.4cm, align=left, font=\fontsize{7}{8.2}\selectfont] at (0.00,-0.080) {LLM extraction$^{*}$:\ \color{gdark}\texttt{analysed}, \texttt{reports\_finding}, \texttt{finding\_clock} \texttt{+1}};
\node[anchor=north east, inner sep=0pt, font=\fontsize{7}{8.2}\selectfont] at (8.80,-0.080) {155,411};
\node[anchor=north west, inner sep=0pt, text width=8.4cm, align=left, font=\fontsize{7}{8.2}\selectfont] at (0.00,-0.430) {PubMed elink, OpenAlex:\ \color{gdark}\texttt{cites}};
\node[anchor=north east, inner sep=0pt, font=\fontsize{7}{8.2}\selectfont] at (8.80,-0.430) {67,798};
\node[anchor=north west, inner sep=0pt, text width=8.4cm, align=left, font=\fontsize{7}{8.2}\selectfont] at (0.00,-0.780) {CpG Library tags:\ \color{gdark}\texttt{mentions\_concept}, \texttt{in\_library\_tag}};
\node[anchor=north east, inner sep=0pt, font=\fontsize{7}{8.2}\selectfont] at (8.80,-0.780) {59,864};
\node[anchor=north west, inner sep=0pt, text width=8.4cm, align=left, font=\fontsize{7}{8.2}\selectfont] at (0.00,-1.130) {EWAS Atlas:\ \color{gdark}\texttt{about\_cpg}, \texttt{about\_trait}, \texttt{from\_study}, \texttt{published\_in}};
\node[anchor=north east, inner sep=0pt, font=\fontsize{7}{8.2}\selectfont] at (8.80,-1.130) {155,743};
\node[anchor=north west, inner sep=0pt, text width=8.4cm, align=left, font=\fontsize{7}{8.2}\selectfont] at (0.00,-1.480) {methylCIPHER:\ \color{gdark}\texttt{uses\_cpg}, \texttt{member\_of}, \texttt{measured\_in}, \texttt{described\_in} \texttt{+1}};
\node[anchor=north east, inner sep=0pt, font=\fontsize{7}{8.2}\selectfont] at (8.80,-1.480) {1,198};
\node[anchor=north west, inner sep=0pt, text width=8.4cm, align=left, font=\fontsize{7}{8.2}\selectfont] at (0.00,-1.830) {CpG Atlas:\ \color{gdark}\texttt{uses\_cpg}, \texttt{unique\_to\_tissue}, \texttt{nearest\_gene} \texttt{+2}};
\node[anchor=north east, inner sep=0pt, font=\fontsize{7}{8.2}\selectfont] at (8.80,-1.830) {42,666};
\node[anchor=north west, inner sep=0pt, text width=8.4cm, align=left, font=\fontsize{7}{8.2}\selectfont] at (0.00,-2.180) {Our keyword rules$^{*}$:\ \color{gdark}\texttt{in\_category}, \texttt{in\_vocabulary}, \texttt{part\_of} \texttt{+1}};
\node[anchor=north east, inner sep=0pt, font=\fontsize{7}{8.2}\selectfont] at (8.80,-2.180) {837};
\node[anchor=north west, inner sep=0pt, text width=8.4cm, align=left, font=\fontsize{7}{8.2}\selectfont] at (0.00,-2.530) {Reactome, GO:\ \color{gdark}\texttt{in\_pathway}, \texttt{in\_go\_process}, \texttt{go\_is\_a}, \texttt{part\_of}};
\node[anchor=north east, inner sep=0pt, font=\fontsize{7}{8.2}\selectfont] at (8.80,-2.530) {42,267};
\node[anchor=north west, inner sep=0pt, text width=8.4cm, align=left, font=\fontsize{7}{8.2}\selectfont] at (0.00,-2.880) {Shared pathways$^{*}$:\ \color{gdark}\texttt{shares\_pathway}};
\node[anchor=north east, inner sep=0pt, font=\fontsize{7}{8.2}\selectfont] at (8.80,-2.880) {70,978};
\node[anchor=north west, inner sep=0pt, text width=8.4cm, align=left, font=\fontsize{7}{8.2}\selectfont] at (0.00,-3.230) {STRING v12.0 physical:\ \color{gdark}\texttt{interacts\_with}};
\node[anchor=north east, inner sep=0pt, font=\fontsize{7}{8.2}\selectfont] at (8.80,-3.230) {81,864};
\node[anchor=north west, inner sep=0pt, text width=8.4cm, align=left, font=\fontsize{7}{8.2}\selectfont] at (0.00,-3.580) {Illumina manifests:\ \color{gdark}\texttt{has\_island\_context}, \texttt{in\_region}, \texttt{part\_of} \texttt{+1}};
\node[anchor=north east, inner sep=0pt, font=\fontsize{7}{8.2}\selectfont] at (8.80,-3.580) {66,390};
\node[anchor=north west, inner sep=0pt, text width=8.4cm, align=left, font=\fontsize{7}{8.2}\selectfont] at (0.00,-3.930) {POLARIS registry:\ \color{gdark}\texttt{plx\_parent}, \texttt{keyed\_to}, \texttt{in\_subgroup}};
\node[anchor=north east, inner sep=0pt, font=\fontsize{7}{8.2}\selectfont] at (8.80,-3.930) {580};
\node[anchor=north west, inner sep=0pt, text width=8.4cm, align=left, font=\fontsize{7}{8.2}\selectfont] at (0.00,-4.280) {KYCG ChromHMM:\ \color{gdark}\texttt{has\_chromatin\_state}};
\node[anchor=north east, inner sep=0pt, font=\fontsize{7}{8.2}\selectfont] at (8.80,-4.280) {21,306};
\node[box, anchor=north west, minimum width=3.4cm, minimum height=0.670cm, inner sep=0pt] (Llit) at (9.33,-0.080) {};
\node[anchor=north west, inner sep=0pt, text width=3.20cm, align=left, font=\fontsize{7}{8.2}\selectfont] at (9.43,-0.150) {{\fontsize{8}{9.4}\selectfont\textbf{Literature}\hfill23,376}\\[0pt]\color{gdark}5,851 papers, 16,240 findings};
\node[box, anchor=north west, minimum width=3.4cm, minimum height=0.670cm, inner sep=0pt] (Lphen) at (9.33,-0.894) {};
\node[anchor=north west, inner sep=0pt, text width=3.20cm, align=left, font=\fontsize{7}{8.2}\selectfont] at (9.43,-0.964) {{\fontsize{8}{9.4}\selectfont\textbf{Traits and clocks}\hfill52,247}\\[0pt]\color{gdark}51,487 associations, 107 clocks};
\node[box, anchor=north west, minimum width=3.4cm, minimum height=0.670cm, inner sep=0pt] (Lpath) at (9.33,-1.708) {};
\node[anchor=north west, inner sep=0pt, text width=3.20cm, align=left, font=\fontsize{7}{8.2}\selectfont] at (9.43,-1.778) {{\fontsize{8}{9.4}\selectfont\textbf{Pathways}\hfill8,622}\\[0pt]\color{gdark}Reactome 2,602, GO 6,020};
\node[box, anchor=north west, minimum width=3.4cm, minimum height=0.670cm, inner sep=0pt] (Lgene) at (9.33,-2.522) {};
\node[anchor=north west, inner sep=0pt, text width=3.20cm, align=left, font=\fontsize{7}{8.2}\selectfont] at (9.43,-2.592) {{\fontsize{8}{9.4}\selectfont\textbf{Genes}\hfill23,923}\\[0pt]\color{gdark}10,640 genes, 13,283 regions};
\node[box, anchor=north west, minimum width=3.4cm, minimum height=0.400cm, inner sep=0pt] (Lcpg) at (9.33,-3.336) {};
\node[anchor=north west, inner sep=0pt, text width=3.20cm, align=left, font=\fontsize{7}{8.2}\selectfont] at (9.43,-3.406) {{\fontsize{8}{9.4}\selectfont\textbf{CpG sites}\hfill21,408}};
\node[boxg, anchor=north west, minimum width=3.4cm, minimum height=0.670cm, inner sep=0pt] (Lvoc) at (9.33,-3.880) {};
\node[anchor=north west, inner sep=0pt, text width=3.20cm, align=left, font=\fontsize{7}{8.2}\selectfont] at (9.43,-3.950) {{\fontsize{8}{9.4}\selectfont\textbf{Vocabularies}\hfill1,485}\\[0pt]\color{gdark}1,287 concepts, 191 terms};
\draw[gmid, line width=2.65pt, dash pattern=on 3pt off 1.6pt] (8.88,-0.180) .. controls (9.18,-0.180) and (9.03,-0.211) .. (9.33,-0.211);
\draw[gmid, line width=1.35pt] (8.88,-0.530) .. controls (9.18,-0.530) and (9.03,-0.313) .. (9.33,-0.313);
\draw[gmid, line width=1.22pt] (8.88,-0.880) .. controls (9.18,-0.880) and (9.03,-0.415) .. (9.33,-0.415);
\draw[gmid, line width=0.37pt] (8.88,-1.230) .. controls (9.18,-1.230) and (9.03,-0.517) .. (9.33,-0.517);
\draw[gmid, line width=0.35pt, dash pattern=on 3pt off 1.6pt] (8.88,-2.280) .. controls (9.18,-2.280) and (9.03,-0.619) .. (9.33,-0.619);
\draw[gmid, line width=0.37pt] (8.88,-0.880) .. controls (9.18,-0.880) and (9.03,-4.045) .. (9.33,-4.045);
\draw[gmid, line width=0.35pt, dash pattern=on 3pt off 1.6pt] (8.88,-2.280) .. controls (9.18,-2.280) and (9.03,-4.215) .. (9.33,-4.215);
\draw[gmid, line width=0.36pt] (8.88,-4.030) .. controls (9.18,-4.030) and (9.03,-4.385) .. (9.33,-4.385);
\draw[gmid, line width=2.64pt] (8.88,-1.230) .. controls (9.18,-1.230) and (9.03,-1.025) .. (9.33,-1.025);
\draw[gmid, line width=0.37pt] (8.88,-1.580) .. controls (9.18,-1.580) and (9.03,-1.127) .. (9.33,-1.127);
\draw[gmid, line width=0.81pt] (8.88,-1.930) .. controls (9.18,-1.930) and (9.03,-1.229) .. (9.33,-1.229);
\draw[gmid, line width=0.36pt, dash pattern=on 3pt off 1.6pt] (8.88,-2.280) .. controls (9.18,-2.280) and (9.03,-1.331) .. (9.33,-1.331);
\draw[gmid, line width=0.35pt] (8.88,-4.030) .. controls (9.18,-4.030) and (9.03,-1.433) .. (9.33,-1.433);
\draw[gmid, line width=0.52pt] (8.88,-1.930) .. controls (9.18,-1.930) and (9.03,-3.456) .. (9.33,-3.456);
\draw[gmid, line width=0.94pt] (8.88,-3.680) .. controls (9.18,-3.680) and (9.03,-3.536) .. (9.33,-3.536);
\draw[gmid, line width=0.67pt] (8.88,-4.380) .. controls (9.18,-4.380) and (9.03,-3.616) .. (9.33,-3.616);
\draw[gmid, line width=0.79pt] (8.88,-2.630) .. controls (9.18,-2.630) and (9.03,-2.666) .. (9.33,-2.666);
\draw[gmid, line width=1.40pt, dash pattern=on 3pt off 1.6pt] (8.88,-2.980) .. controls (9.18,-2.980) and (9.03,-2.793) .. (9.33,-2.793);
\draw[gmid, line width=1.56pt] (8.88,-3.330) .. controls (9.18,-3.330) and (9.03,-2.921) .. (9.33,-2.921);
\draw[gmid, line width=0.74pt] (8.88,-3.680) .. controls (9.18,-3.680) and (9.03,-3.048) .. (9.33,-3.048);
\draw[gmid, line width=0.54pt] (8.88,-2.630) .. controls (9.18,-2.630) and (9.03,-2.043) .. (9.33,-2.043);
\node[anchor=north west, inner sep=0pt, font=\fontsize{7}{8.2}\selectfont] at (12.95,-0.080) {clock source papers};
\fill[accent] (12.95,-0.370) rectangle (15.039,-0.500);
\draw[glight, line width=0.4pt] (15.039,-0.435) -- (15.200,-0.435);
\node[anchor=west, inner sep=1.5pt, font=\fontsize{7}{8.2}\selectfont] at (15.200,-0.435) {93\%};
\node[anchor=north west, inner sep=0pt, font=\fontsize{7}{8.2}\selectfont] at (12.95,-0.825) {catalogued EWAS papers};
\fill[accent] (12.95,-1.115) rectangle (14.699,-1.245);
\draw[glight, line width=0.4pt] (14.699,-1.180) -- (15.200,-1.180);
\node[anchor=west, inner sep=1.5pt, font=\fontsize{7}{8.2}\selectfont] at (15.200,-1.180) {78\%};
\node[anchor=north west, inner sep=0pt, font=\fontsize{7}{8.2}\selectfont] at (12.95,-1.570) {epigenetic clock papers};
\fill[accent] (12.95,-1.860) rectangle (14.216,-1.990);
\draw[glight, line width=0.4pt] (14.216,-1.925) -- (15.200,-1.925);
\node[anchor=west, inner sep=1.5pt, font=\fontsize{7}{8.2}\selectfont] at (15.200,-1.925) {56\%};
\node[anchor=north west, inner sep=0pt, font=\fontsize{7}{8.2}\selectfont] at (12.95,-2.315) {methylation and ageing};
\fill[gmid] (12.95,-2.605) rectangle (13.657,-2.735);
\draw[glight, line width=0.4pt] (13.657,-2.670) -- (15.200,-2.670);
\node[anchor=west, inner sep=1.5pt, font=\fontsize{7}{8.2}\selectfont] at (15.200,-2.670) {31\%};
\node[anchor=north west, inner sep=0pt, font=\fontsize{7}{8.2}\selectfont] at (12.95,-3.060) {EWAS (title or abstract)};
\fill[gmid] (12.95,-3.350) rectangle (13.579,-3.480);
\draw[glight, line width=0.4pt] (13.579,-3.415) -- (15.200,-3.415);
\node[anchor=west, inner sep=1.5pt, font=\fontsize{7}{8.2}\selectfont] at (15.200,-3.415) {28\%};
\node[anchor=north west, inner sep=0pt, font=\fontsize{7}{8.2}\selectfont] at (12.95,-3.805) {all DNA methylation (MeSH)};
\fill[gmid] (12.95,-4.095) rectangle (13.071,-4.225);
\draw[glight, line width=0.4pt] (13.071,-4.160) -- (15.200,-4.160);
\node[anchor=west, inner sep=1.5pt, font=\fontsize{7}{8.2}\selectfont] at (15.200,-4.160) {5\%};
\end{tikzpicture}
\caption{Composition and construction of the store. (a) Each source appears with its relation types (kinds of link, such as \texttt{uses\_cpg} from a clock to a CpG site) and edge count, and a line as wide as the count joins it to the level its edges start from. An unstarred source and a solid line copy a source's own record, for example a clock's CpG list or an array manifest's probe row that places a CpG site in a gene region. A starred source and a dashed line mark edges that our code or a language model made, among them the literature edges extracted from papers. (b) The levels of Fig.~\ref{fig:gog} and the vocabularies that tag them, with each level's entity count. Each box names only its largest entity types. (c) For each set of papers, the share that the store holds, matched by PubMed identifier. Black bars mark the literatures the store was built from. KYCG is an annotation knowledgebase for array probes (CpG sites).}
\label{fig:store}
\end{figure*}

\subsection{Protocol and statistics}
\label{sec:protocol}
Before beginning, we wrote a protocol that names the questions, the arms, the three comparisons and the rule that decides each, one for each part of MethylForms (Section~\ref{sec:methylforms}): the many-type paths, the grid of field-and-aspect questions and the counter-case of top-$k$, negation and count questions. After seeing results we changed no questions or deciding rules, but chose the reported graph engine (the protocol's engine gave the same verdicts) and rescored every episode with pre-set scoring rules the scorer had omitted (one widened), turning scores only from wrong to right. The path comparison asks whether \modelname is more accurate than SQL on the 44 many-type path questions. It holds if the lower 95\% bound of the difference is above 0 and the graph leads on both 7-type and 13-type paths. We chose the path shapes because pilot runs on earlier question sets showed that SQL and a graph differ on them (Appendix~\ref{app:pilots}), and every test question is new. The grid comparison asks whether graph and SQL are equivalent. It holds if the 90\% interval sits inside $\pm 5$\%. The abstract and Table~\ref{tab:primary} report the wider 95\% interval, which also sits inside this margin. The counter-case comparison asks whether SQL is better there. We call the protocol's run the main run. We adjust the three $p$ values by Holm's method, which caps the chance of any false positive among them at 0.05. Questions from one template tend to fail together, so a per-question interval can be too narrow. Grid and counter-case intervals therefore take the wider of two: a bootstrap over whole templates, and a per-question interval on the grid or a $t$ interval over templates on the counter-case. The 44 path questions come from 2 templates, so their bootstrap resamples questions within the 7-type and 13-type sets. An accuracy gap is one percentage minus another, so a gap of 52.3\% means 100\% against 47.7\%. Token changes are relative.

\section{Results}
\label{sec:results}

\subsection{MethylGraph}
\label{sec:graph}
\modelname holds 131,061 entities of 30 types and 766,902 edges of 35 relation types (Fig.~\ref{fig:store}). Our code or a language model made 227,226 of these edges (starred in Fig.~\ref{fig:store}a). The largest types are EWAS associations (51,487), CpG sites (21,408), clock findings from papers (16,240), gene regions (13,283), genes (10,640) and papers (5,851). These CpG sites are all those used by 78 of the 107 clocks. The 107 clocks are the graph's hubs, the entities with the most links: the median clock has 140 links, the median gene 22 and the median CpG site 6. Because 10 of the 78 clocks with CpG lists use at least 1,000 CpG sites, a route through any of them can fan out to thousands of entities.

We measured how much of the clock and EWAS literature the literature layer holds by matching the store's papers that have a PubMed identifier (5,569 of \covPapers{}) against PubMed queries fetched on \covFetched{}. The layer holds \covEwasPct\% of the papers behind two EWAS catalogs \citep{ewascatalog2022,ewasatlas2019} and \covClockPct\% of PubMed papers on epigenetic clocks or epigenetic age (Fig.~\ref{fig:store}c). It holds only \covMeshPct\% of papers under PubMed's DNA Methylation subject heading, so its coverage is limited to the clock and EWAS literature. The extraction read \covFullText{} of these papers in full text.

\subsection{All five forms}
\label{sec:files}
\begin{figure}[t]
\centering
\includegraphics[width=\linewidth]{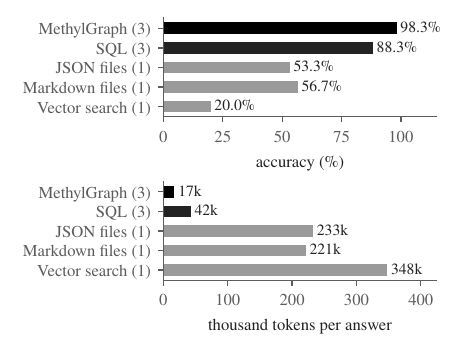}
\caption{Accuracy (top, higher is better) and tokens per answer (bottom) of each arm on the 60-question subset (40 grid, 20 path). Files and vector search were far less accurate than \modelname and SQL and read five to eight times SQL's tokens. The number after each arm is its samples per question, one each for JSON, Markdown and vector and three for the graph and SQL, whose bars are means over the same questions.}
\label{fig:subset}
\end{figure}
We first compared all five forms. Because pilot runs had shown files and vector search far behind SQL (Appendix~\ref{app:pilots}), the protocol ran those three arms on 60 test questions drawn before the run, 40 grid and 20 path. On these 60 questions, JSON files scored 53.3\%, Markdown 56.7\% and vector search 20.0\%, far below SQL at 88.3\% and \modelname at 98.3\% (Fig.~\ref{fig:subset}). \modelname led Markdown, the third-best form, by 41.7\% before rounding and used 92\% fewer tokens. The JSON arm used 5.5 times SQL's tokens, Markdown 5.2 and vector search 8.2 (Appendix~\ref{app:arms}).

\begin{table}[!t]
\centering\footnotesize\setlength{\tabcolsep}{2.4pt}
\begin{tabularx}{\linewidth}{@{}>{\raggedright\arraybackslash}p{2.75cm}rr>{\raggedright\arraybackslash}p{1.55cm}>{\raggedright\arraybackslash}X@{}}
\toprule
Comparison & $n$ & Diff. & Interval & Verdict \\
\midrule
Paths, graph$-$SQL & 44 & $+52.3$ & 42.4, 62.1 & supported, $p<0.001$ \\\addlinespace[3pt]
Grid, graph$-$SQL & 307 & $-0.6$ & $-1.7$, 0.5 & equivalent \\\addlinespace[3pt]
Counter-case, SQL$-$graph & 88 & $+0.3$ & $-1.5$, 2.1 & SQL no better \\
\bottomrule
\end{tabularx}
\caption{The three comparisons fixed in the protocol, on the locked test split, three samples per question, over $n$ questions. Differences are in \%, positive when the first-named arm is more accurate, with 95\% intervals, and graph means \modelname. They are protocol estimates, which weight each grid cell or path shape equally, so they can differ by 0.1 from plain means (100\% against 47.7\%, 97.7\% against 98.3\%, 98.5\% against 98.1\%). $p$ is Holm-adjusted.}
\label{tab:primary}
\end{table}

\subsection{MethylGraph against SQL}
\label{sec:sql}
\begin{figure*}[t]
\centering
\includegraphics{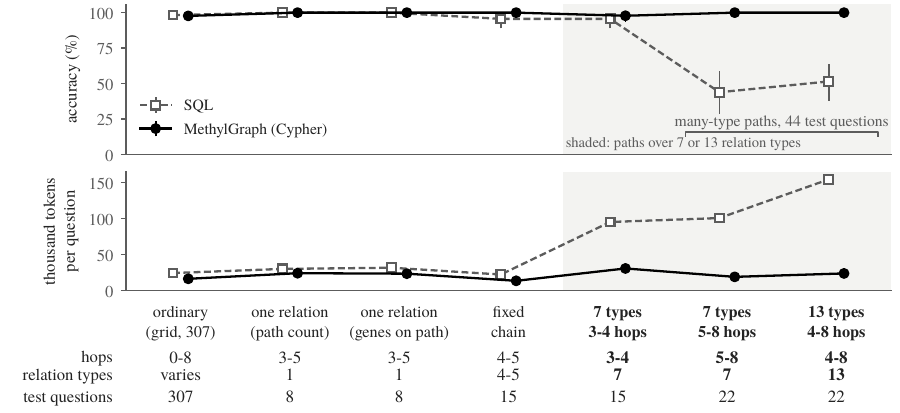}
\caption{SQL's accuracy falls and its token use rises on the many-type paths, while \modelname stays near 100\% and near its grid token use. Top: accuracy with 95\% intervals from resampling questions. Bottom: tokens per question, input and output. Columns run from the grid to the path shapes, ordered by allowed relation types and then by hops.}
\label{fig:ladder}
\end{figure*}
On the 307 grid questions \modelname scored 97.7\% and SQL 98.3\%, and the two were equivalent under the $\pm 5$\% margin of the grid comparison (Table~\ref{tab:primary}). No aspect differed by more than 3.1\%. The graph agent used 32\% fewer tokens than the SQL agent (95\% interval 28\% to 37\%). It made about as many calls per episode, 2.9 against SQL's 2.7. A likely source of the gap is the schema, which each agent reads at the start and carries in its context for every later turn. The SQL schema describes 105 edge tables in 29,428 characters, and the graph schema describes 35 relation types in 13,749. SQL was no better on the counter-case, where we expected it to win, leading by 0.3\% (98.5\% against 98.1\%, $-1.5$ to 2.1). On the counter-case the graph used 36\% fewer tokens than SQL (27\% to 43\%).

On the many-type paths the graph answered every question right and SQL was right on 43.9\% (7 types) and 51.5\% (13 types), so the graph led the path comparison by 52.3\% (100\% against 47.7\%, $p<0.001$, Fig.~\ref{fig:ladder}). Accuracy was similar on paths over one relation type, fixed chains and 7-type paths of 3 to 4 hops. The gap appears only on the long paths that may use many kinds of link, whose 44 questions come from two templates. The graph agent also used 83\% fewer tokens than the SQL agent on these 44 questions (95\% interval 80\% to 85\% fewer). In a post hoc analysis, each extra hop within a template added 12.5\% to SQL's tokens (1.6 to 25.9) and no detectable amount to the graph's tokens (Appendix~\ref{app:added}).

\label{sec:paths}On the many-type paths, the SQL agent's recursive search stalled while the graph agent used Cypher's built-in shortest-path search. Cypher answers a many-type path question as one pattern, whereas SQL needs a recursive query whose step unions every relevant edge table in both directions and repeats until the search reaches the target. An SQL episode took 630\,s on average, against the graph's 40\,s. Following its dialect card, the SQL agent searched from one end. On one question the route reached a clock that uses 1,711 CpG sites, the search added all of them at the next step, and the query ran to the 300\,s limit. The agent then dropped the clock relation and reported a longer, wrong path (Fig.~\ref{appfig:hub} in Appendix~\ref{app:prompt}). In 109 of SQL's 132 episodes on the 44 questions, a query reached the limit. Of those, 65 ended wrong, against 4 of the other 23. The graph answered all 132 right, with 2 queries reaching the limit.

\label{sec:added}A post hoc text-to-Cypher baseline \citep{ozsoy2025text2cypher}, which answers from the result of one Cypher query, trailed the graph by 40.9\% on the many-type paths (100\% against 59.1\%) and by 77.5\% on the counter-case (98.1\% against 20.5\%, Appendix~\ref{app:added}).

\subsection{Two further models}
\label{sec:planning}
\begin{figure}[t]
\centering
\includegraphics[width=\linewidth]{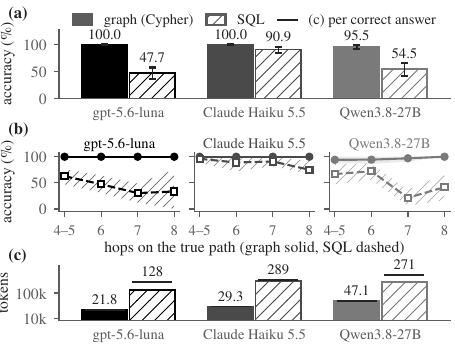}
\caption{With the graph every model answered nearly every many-type path question and used 83 to 90\% fewer tokens than with SQL. (a) Accuracy, 132 episodes per bar, with 95\% intervals over questions. (b) Accuracy by hops on the true path (17, 12, 11 and 4 questions). (c) Thousands of input and output tokens per question, on a log scale, with a tick at tokens per correct answer. An unanswered episode counts as wrong.}
\label{fig:models}
\end{figure}
We gave two further models the same test questions, prompt and tools: Claude Haiku 5.5, Anthropic's smallest model tier, and Qwen3.8-27B, an open-weight model of 27 billion parameters. Both reproduced the grid and counter-case verdicts (Appendix~\ref{app:added}). With the graph every model answered 95.5 to 100\% of the 44 many-type path questions right, and with SQL the models differed (Fig.~\ref{fig:models}a). Each model also used 83 to 90\% fewer tokens with the graph than with SQL (Fig.~\ref{fig:models}c). The graph led by 52.3\% for gpt-5.6-luna (100\% against 47.7\%), by 40.9\% for Qwen3.8-27B (\mcQwenGraph\% against \mcQwenSQL\%, protocol estimate, Table~\ref{apptab:models}) and by only 9.1\% for Claude Haiku 5.5 (100\% against 90.9\%), which had the best SQL accuracy. Qwen3.8-27B's SQL accuracy fell to \mcQwenSQLHopSeven\% at 7 hops while its graph accuracy held (Fig.~\ref{fig:models}b).

gpt-5.6-luna and Claude Haiku 5.5 wrote the recursive SQL search in 100\% and 97.7\% of episodes, by a median of their third query. Qwen3.8-27B wrote one in 65.2\% of episodes, and a search over five or more edge tables in only 40.2\%, with the first such search at a median of its 16th query. It also spent 7.6 times as many reasoning tokens on an SQL episode as on a graph one (Appendix~\ref{app:added}). Of its 132 SQL episodes, \mcQwenContextFull{} filled the context window before answering and were scored wrong.

\section{Conclusion}
We built \modelname, a multilayer heterogeneous knowledge graph of DNA methylation literature and concepts, with 131,061 entities in six levels. Its literature layer holds \covEwasPct\% of the papers behind catalogued EWAS and \covClockPct\% of clock papers. The graph matched SQL on ordinary questions with 32\% fewer tokens. On long paths across many kinds of link, the graph answered nearly every question, while SQL's recursive search stalled at clocks. With the graph, one open-weight model came within 4.5\% of two API models (95.5\% against 100\%). On 60 questions, files and vector search answered far fewer questions at five to eight times SQL's tokens.\label{endcontent}

\section*{Limitations}
We studied one domain, DNA methylation, and other kinds of knowledge may favour other forms. Every form held the same facts, so the results speak to how knowledge is stored rather than how much of it is covered, and each ground truth inherits any error in those facts, including misreadings by the language-model extraction. The main run used one model, and the two further models ran only the three comparisons. The questions come from templates, so their wording is narrower than a scientist's, and the many-type path questions come from only two templates. We tested one SQL schema and one dialect card per query language, so part of the gaps may reflect those choices.
\section*{Acknowledgements}
We used AI coding and writing assistants to help write and debug experiment code and to draft and edit prose. All code, experimental numbers, analyses, and citations were verified by the authors, who take full responsibility for the paper.

\section*{Conflict of interest}
None declared.

\bibliography{refs}

\appendix
\section{Data and code availability}
The MethylForms v1 release will hold the questions with ground truths and split, the scorer and its rulings, the run and decision scripts, the facts manifest with its hash, and every episode of the run. Ground truths resting on CpG Atlas edges (CC BY-NC-ND 4.0) and on the POLARIS registry need a licence decision before release, and a flag in the release script leaves them out.

\section{The prompt and one question}
\label{app:prompt}
\begin{figure*}[!t]
\centering
\includegraphics{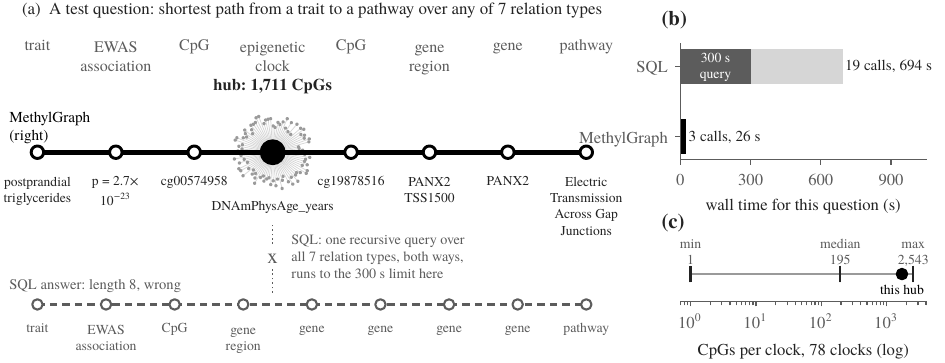}
\caption{Without a built-in shortest-path search, the SQL agent stalled at a hub, a clock that uses many CpG sites. (a) A test question: the true shortest path from a trait to a pathway runs through the clock DNAmPhysAge\_years, which uses 1,711 CpG sites, drawn as spokes that stand for 20 sites each. We show it because it is the first question, by identifier, that meets three conditions: SQL missed it in all three samples, the graph answered it in all three, and its true path crosses a clock. The SQL agent's recursive search fanned out from the trait through every CpG site of the clock, and its query ran to the 300\,s limit. The agent then dropped the clock relation and answered with a path of length 8 that avoids the clock (dashed), whereas the \modelname agent wrote one shortest-path pattern and answered right. (b) Calls and wall time for this question. (c) CpG sites per clock among the 78 clocks with CpG lists: the median clock uses 195 and the largest 2,543.}
\label{appfig:hub}
\end{figure*}

Every arm gets the same system prompt (Fig.~\ref{appfig:prompt}). The question of Figure~\ref{appfig:hub} reads in full: ``Treat the store as an undirected graph that has only these relations: interacts\_with, in\_pathway, part\_of, in\_region, uses\_cpg, about\_cpg, about\_trait. What is the length of the shortest path between the trait `triglyceride postprandial responses to a high-fat dietary challenge' and the pathway `Electric Transmission Across Gap Junctions', and what are the entity types of the nodes in between, in order from the first to the second? Every shortest path between them passes through the same sequence of types. Use the node table names for the types and leave out the two ends. Answer in the form `\textless{}length\textgreater{}: \textless{}type\textgreater{} \textgreater{} \textless{}type\textgreater{} \textgreater{} ...'.'' Its ground truth is 7: ewas\_association \textgreater{} cpg \textgreater{} clock \textgreater{} cpg \textgreater{} gene\_region \textgreater{} gene. The 13-type set adds cites, published\_in, from\_study, described\_in, mentions\_clock and keyed\_to to these 7.

\begin{figure*}[t]
\centering
\fbox{\begin{minipage}{0.95\textwidth}\footnotesize\raggedright\setlength{\parskip}{3pt}
You answer one question using a DNA methylation knowledge base that you can reach only through the tools you have.

The knowledge base holds: 21,408 CpG probes, every CpG of the named epigenetic clocks in the CpG Atlas; which clocks use each CpG, with the CpG's weight for three clocks (Horvath1, Hannum, PhenoAge) and membership only for the others; catalog metadata for about 100 clocks, some with no CpGs stored (among them the principal-component clocks SystemsAge and PCClocks); for each CpG its gene regions and genes (Illumina 450k manifest), its CpG island relation, its Roadmap ChromHMM chromatin state, and CpG Atlas annotations (transposable-element class, hallmark CpG sets, tissue-unique methylation, PRC2 binding, test-retest ICC, immune-invariant, causal aging CpGs); HGNC gene names and aliases; Reactome pathways with their parent-child hierarchy; EWAS Atlas trait associations for those CpGs (the CpG Atlas's copy of EWAS Atlas), with traits grouped into categories; for CpGs in no gene, the nearest gene with its distance to the transcription start site; GO biological processes for genes in no Reactome pathway; gene-to-gene links by shared pathways and by STRING physical protein interactions; the POLARIS registry [of a methylation laboratory] (clocks, interventions, phenotypes, risk factors, tissues and other concepts, with PLX ids, parents and clock subgroups), with store clocks and traits keyed to it; and the CpG Library, about 5,000 papers each tagged with the POLARIS concepts it mentions, where concepts are grouped by Library tags such as ``diet/nutrition'' or ``exercise/physical'', and which papers cite which.

Use the tools to find the answer. Do not answer from memory. If what the question asks for is not in the knowledge base, the answer is NOT\_IN\_STORE.\\
When a named entity is not in the store, answer NOT\_IN\_STORE and do not substitute a near match.\\
When the question names entities (genes, clocks), answer with a flat list of those entities, not pairs or rows.

End your reply with exactly one final line:\\
ANSWER: \textless{}answer\textgreater{}\\
where \textless{}answer\textgreater{} is a single value, a number, or a JSON list of values when there are several. Give names and labels (gene symbols, CpG ids such as cg16867657, trait or concept names, PubMed IDs), not internal ids.
\end{minipage}}
\caption{The system prompt every arm gets, verbatim. Each arm's tools add their own descriptions and the descriptions of the relation types. The SQL and \modelname arms also get a dialect card, a short guide to their query language.}
\label{appfig:prompt}
\end{figure*}

\section{The arms}
\label{app:arms}
We list each arm's store, interface and run in Table~\ref{apptab:arms}. The turn, row and character limits of Section~\ref{sec:arms}, our harness's defaults, were seldom reached in the main run. SQL and \modelname each ran 1,455 test episodes, of which 2 SQL episodes stopped at 25 turns and none in either arm reached 1,800\,s. The character limit cut 11 of 4,301 SQL tool results and 14 of 3,059 \modelname tool results. We also preregistered a further arm, SQL through nine typed tools, which did worse than SQL in all three comparisons.

\begin{table}[h]
\centering\scriptsize\setlength{\tabcolsep}{3pt}\renewcommand{\arraystretch}{1.1}
\begin{tabularx}{\linewidth}{@{}>{\raggedright\arraybackslash}p{1.35cm}>{\raggedright\arraybackslash}X>{\raggedright\arraybackslash}p{1.35cm}@{}}
\toprule
Arm & Store and interface & Run \\
\midrule
SQL & SQLite, 30 entity tables and 105 edge tables, one per relation and endpoint type. \texttt{schema()}, read-only \texttt{sql()} & 485 test $\times$ 3 \\
\modelname & Neo4j Community 2026.09.0, 30 node and 35 relationship types. \texttt{schema()}, read-only \texttt{cypher()} & 485 test $\times$ 3 \\
JSON, Markdown & one file per entity in 30 folders, holding its outgoing links. List, read lines, grep & 60 $\times$ 1 \\
Vector & 204,061 chunks (each entity's text, split at 1,200 characters), all-MiniLM-L6-v2, top-$k$ with $k \le 15$ & 60 $\times$ 1 \\
Text-to-Cypher & Text2Cypher \citep{ozsoy2025text2cypher} as neo4j-graphrag 1.22.0 ships it, plus our rule for answering when an entity is not in the store, on the same Neo4j store. One call writes a Cypher query, the query runs once, and a second call answers from the returned records & 701 $\times$ 3 \\
\bottomrule
\end{tabularx}
\caption{Store, interface and run of each arm, all with gpt-5.6-luna. The Run column gives questions $\times$ samples, where a sample is one independent episode of a question. In the vector row, $k$ is the number of chunks returned.}
\label{apptab:arms}
\end{table}

On the 60-question subset, the differences from SQL of the JSON, Markdown and vector arms, $-35.0$\%, $-31.7$\% and $-68.3$\%, had 95\% intervals of $-48.9$ to $-21.7$, $-44.4$ to $-18.9$ and $-78.9$ to $-57.2$. The same three arms read 5.5, 5.2 and 8.2 times SQL's tokens.

\section{Public sources}
\label{app:sources}
We built the knowledge base from public sources, each listed with its licence in Table~\ref{apptab:sources}. Code mapped each extracted name to the POLARIS vocabulary registry, and gpt-5.6-luna, the model that ran the extraction, resolved the rest. We use this registry only to map names and do not evaluate it. We ran one pass over the CpG Library, an expert-curated collection of methylation papers, and the papers behind the store's EWAS studies and clocks. Table~\ref{apptab:examples-src} pairs one source-built record and one extracted record, as released, with the entities and typed edges we built from them.

\begin{table}[t]
\centering\scriptsize\renewcommand{\arraystretch}{1.15}
\begin{tabularx}{\linewidth}{@{}>{\raggedright\arraybackslash}p{2.3cm}>{\raggedright\arraybackslash}X>{\raggedright\arraybackslash}p{1.75cm}@{}}
\toprule
Source & What it gives & Licence \\
\midrule
methylCIPHER & clock CpG sets, weights, metadata & BSD 3-Clause \\
Illumina 450k and EPIC manifests & CpG to gene, region, island & product file \\
KYCG knowledgebase & chromatin state & none stated \\
EWAS Atlas \citep{ewasatlas2019}, through the CpG Atlas's copy & CpG to trait associations, studies & free use with citation \\
EWAS Catalog \citep{ewascatalog2022} & the coverage check only & free use with citation \\
Reactome \citep{milacic2024reactome}, GO, HGNC & pathways, processes, gene names & CC0, CC BY 4.0 \\
STRING v12.0 physical \citep{szklarczyk2023string} & protein interactions & CC BY 4.0 \\
PubMed, OpenAlex & papers, citations, abstracts & public metadata, CC0 \\
CpG Atlas \citep{armstrong2026cpgatlas} & clock membership, nearest gene, tissue, repeat and hallmark annotations (42,666 edges) & CC BY-NC-ND 4.0 \\
CpG Library & papers and their tags & not public \\
POLARIS registry & concepts and their hierarchy & not public \\
Our extraction and rules & paper findings (gpt-5.6-luna), trait categories, shared pathways & ours \\
\bottomrule
\end{tabularx}
\caption{Public sources of the knowledge base, what each gives and its licence.}
\label{apptab:sources}
\end{table}

\begin{table*}[t]
\centering\scriptsize\renewcommand{\arraystretch}{1.2}
\begin{tabularx}{\textwidth}{@{}>{\raggedright\arraybackslash}p{1.6cm}>{\raggedright\arraybackslash\ttfamily}p{6.0cm}>{\raggedright\arraybackslash}X@{}}
\toprule
Source & \normalfont Record & Entities and edges in the store \\
\midrule
EWAS Atlas association (CpG Atlas copy) & ProbeID: cg16867657\newline Association\_ID: 590627\newline trait: aging\newline case\_description: age\newline correlation: pos\newline p\_value: 0\newline rank\_in\_study: 1\newline study\_ID: ES00056\newline PMID: 24163245 & assoc:590627 (\texttt{ewas\_association}: direction positive, p\_value 0.0, rank\_in\_study 1)\newline assoc:590627 \textbf{about\_cpg} cpg:cg16867657\newline assoc:590627 \textbf{about\_trait} trait:aging\newline assoc:590627 \textbf{from\_study} study:ES00056\newline study:ES00056 \textbf{published\_in} paper:24163245\newline trait:aging \textbf{in\_category} traitcat:aging\_development\newline Trait category by our keyword rule. \\
\addlinespace
Paper, PubMed 42625100 & \textit{Abstract sentence:} ``For most adverse events, DNAm PhenoAge demonstrated adjusted odds ratios that were comparable to or greater than those observed for chronological age.''\newline \textit{Extracted record (pass2-v3, excerpt):}\newline \ttfamily\raggedright \{"clocks": [\{"name": "DNAm PhenoAge", "role": "evaluated"\}], "outcomes": ["perioperative adverse events", "postoperative adverse events"], "methods": ["DNAm PhenoAge calculation according to Levine et al.", "multivariable logistic regression", ...], "clock\_findings": [\{"clock": "DNAm PhenoAge", "tested\_against": "perioperative adverse events", "direction": "unstated", "evidence": "For most adverse events, DNAm PhenoAge demonstrated adjusted odds ratios that were comparable to or greater than those observed for chronological age."\}]\} & DNAm PhenoAge / perioperative adverse events (\texttt{clock\_finding}: direction unstated, evidence the quoted sentence)\newline paper:42625100 \textbf{reports\_finding} finding:42625100:0\newline paper:42625100 \textbf{analysed} PLX:000005 PhenoAge \{as\_named: DNAm PhenoAge, role: clock evaluated\}\newline paper:42625100 \textbf{analysed} PLX:000783 Logistic regression \{as\_named: multivariable logistic regression, role: method\}\newline paper:42625100 \textbf{analysed} PLX:000805 Discrimination (ROC/AUC) \{as\_named: model discrimination, fit, and classification performance comparison, role: method\}\newline paper:42625100 \textbf{analysed} PLX:001145 Surgical outcomes \{as\_named: perioperative adverse events, role: outcome\}\newline finding:42625100:0 \textbf{finding\_clock} PLX:000005 PhenoAge\newline finding:42625100:0 \textbf{tested\_against} PLX:001145 Surgical outcomes\newline The record's other names made no edge, because none matched a concept allowed for that name's role. The 4 \textbf{mentions\_concept} edges of this paper come from the CpG Library tags, not from the extraction. \\
\bottomrule
\end{tabularx}
\caption{Source records as released, beside the store entities and typed edges built from them. Edge attributes are in braces. Each source-built edge copies a relation that the source names.}
\label{apptab:examples-src}
\end{table*}

\section{Post hoc analyses and further models}
\label{app:added}
To compare the agent with a fixed query pipeline on the same Neo4j store, we ran Text2Cypher as a one-shot baseline (Table~\ref{apptab:arms}) on gpt-5.6-luna at three samples per question, with intervals from the estimators of Section~\ref{sec:protocol}. The answer call follows our absent-entity rule, which tells the model to answer NOT\_IN\_STORE when the store lacks what the question names. The differences below are protocol estimates, which weight each grid cell or path shape equally, so they differ from the plain means. \modelname led it by 56.2\% (97.7\% against 40.7\%, 46.4 to 65.5) on the 307 grid questions, 77.5\% (98.1\% against 20.5\%, 56.8 to 98.1) on the 88 counter-case questions, 70.3\% (99.6\% against 38.5\%, 64.7 to 75.9) on the 90 path questions and 40.9\% (100\% against 59.1\%, 30.3 to 52.3) on the 44 many-type path questions.

We ran SQL and \modelname on Neo4j with Claude Haiku 5.5 and Qwen3.8-27B to test whether the three comparisons hold beyond gpt-5.6-luna (Table~\ref{apptab:models}). Claude Haiku 5.5 ran through the Anthropic Messages API with adaptive thinking at medium effort. We served Qwen3.8-27B with FP8 weights on dedicated vLLM servers, each on one A40 GPU, with a 32k-token context window. It ran with thinking on and with the model's default sampling settings, 8 episodes at a time, with 900\,s per model call because each server queues the calls of its concurrent episodes. Both models had the main run's prompt, tools and questions, and Claude Haiku 5.5 also had the main run's limits. The SQL tool accepts only a query that begins with SELECT or WITH, so it refused 243 of Qwen3.8-27B's queries on the 44 many-type path questions, each of which opened with a comment, and 39 of the 80 episodes with a refused query were right, against 33 of the 52 without. We compare tokens only within a model, graph against SQL, because thinking, caching and serving differ between the models. Model size is confounded with family, serving and thinking setup, and only Qwen3.8-27B's size is public.

Qwen3.8-27B spent 32,214 reasoning tokens per SQL episode against 4,234 per graph episode.

\begin{table}[t]
\centering\footnotesize\setlength{\tabcolsep}{2.4pt}
\begin{tabularx}{\linewidth}{@{}>{\raggedright\arraybackslash}Xccc@{}}
\toprule
Model & Paths (44) & Grid & Counter-case \\
\midrule
gpt-5.6-luna & $+52.3$ & $-0.6$ & $+0.3$ \\
 & 42.4, 62.1 & $-1.7$, 0.5 & $-1.5$, 2.1 \\\addlinespace[3pt]
Claude Haiku 5.5 & $+9.1$ & $+0.3$ & $-1.0$ \\
 & 3.8, 15.2 & $-0.3$, 1.0 & $-4.8$, 2.9 \\\addlinespace[3pt]
Qwen3.8-27B & $+40.9$ & $+0.6$ & $-0.4$ \\
 & 28.8, 53.0 & $-0.1$, 1.4 & $-1.7$, 1.0 \\
\bottomrule
\end{tabularx}
\caption{With every model, \modelname is more accurate than SQL on the 44 many-type path questions ($p<0.001$). The two are equivalent on the grid, and SQL is not better on the counter-case. Rows give the three comparisons of Table~\ref{tab:primary} for each model, on the same test questions at three samples per question. Each cell is the difference in \%, computed before rounding, with its 95\% interval: \modelname minus SQL on paths and the grid, and SQL minus the graph on the counter-case. $p$ is Holm-adjusted within each model.}
\label{apptab:models}
\end{table}

In a post hoc analysis, we measured how token use changes with path length on the five path templates that have questions of more than one length. Within these templates, each extra hop raised SQL's tokens per question by 12.5\% (1.6 to 25.9). The same hop changed \modelname's tokens by $-7.5$\% ($-15.7$ to 8.4).

\section{Pilot runs}\label{app:pilots}
To choose the question shapes and limits, we ran pilots before writing the protocol, with gpt-5.6-luna on earlier question sets over the same facts and with \modelname on a different graph engine. On the 315 test questions of a pilot grid, \modelname and SQL differed by $-1.3$\% (95\% interval $-3.1$ to 0.3). JSON files, Markdown files and the vector index trailed SQL by 33.3\%, 34.6\% and 61.9\% on the questions each reached, so the protocol ran these three arms on a 60-question subset. On long paths, SQL and Cypher were equally accurate on fixed chains of four to six hops and came apart only on shortest paths that may use any of several relation types. Two tests of that shape found \modelname ahead of SQL (98.8\% against 69.1\% on 27 questions, 95.0\% against 56.7\% on 20 new ones), and these shapes became the 7-type and 13-type many-type path questions. All 41 episodes that hit the first test's limits of 60\,s per call or 900\,s per episode were SQL episodes, so the protocol set 300\,s and 1,800\,s. No pilot episode enters any reported number, and a code test checks that no MethylForms question repeats a pilot question.

\end{document}